\pdfoutput=1
\documentclass[journal]{IEEEtran}
\usepackage{graphicx}
\usepackage{booktabs}
\usepackage{array}
\usepackage{amsmath,amssymb}
\usepackage{url}
\usepackage{cite}
\usepackage{microtype}
\AtBeginDocument{\microtypesetup{protrusion=false,expansion=false}}
\usepackage[hidelinks]{hyperref}
\usepackage{pdfpages}
\AddToShipoutPictureBG*{\AtTextLowerLeft{\raisebox{-28pt}{\parbox[t]{\textwidth}{\centering\footnotesize This work has been submitted to the IEEE for possible publication. Copyright may be transferred without notice, after which this version may no longer be accessible.}}}}
\newcommand{\answer}[1]{\emph{#1}}

\begin{document}
\bstctlcite{IEEEexample:BSTcontrol}
\title{What Limits Thermal Infrared Object Detection? A Controlled Study across Five Benchmarks}

\author{Guoqing~Zhu, Chao~Tian, Chao~Yang, Honghu~Pan, Qiang~Wang,~\IEEEmembership{Member,~IEEE}, and~Zhenyu~He,~\IEEEmembership{Senior~Member,~IEEE}\thanks{Guoqing Zhu, Chao Tian, Chao Yang, Qiang Wang, and Zhenyu He are with the School of Computer Science and Technology, Harbin Institute of Technology, Shenzhen, Shenzhen 518055, China. Corresponding author: Zhenyu He (e-mail: zhenyuhe@hit.edu.cn).}\thanks{Honghu Pan is with Hunan University, Changsha, China.}}

\markboth{Preprint}{What Limits Thermal Infrared Object Detection?}

\maketitle

\begin{abstract}
  Detection methods for thermal infrared images in driver assistance and roadside monitoring are usually compared by an overall score from one training run. Such a score shows neither whether the margin between two methods exceeds the training variance nor which objects remain undetected. We examine both questions in a controlled study on five benchmarks. We train four detectors with three seeds, re-evaluate 40 published models under one protocol and stratify recall by object size and local contrast. On KAIST, we also train one detector with thermal, visible and fused input. The training variance can rival the margins between published methods, so such a margin from one training run cannot be attributed to the method. On LLVIP, three runs of one detector cover 12 of 21 published results. Recall is limited mainly by object size on FLIR, CVC-14 and SCUT-FIR but by local contrast on KAIST, where it rises with contrast at every object size. Pedestrians darker than their surroundings are missed most often by every examined model on KAIST, and part of this difficulty is specific to thermal input. Six modules that implement published mechanisms each improve the quantity they target in at most two of three repeated runs. The change in mean average precision does not reveal whether a module improves this quantity. Reliable comparisons therefore require the mean and range of at least three training runs and recall stratified by object size and local contrast. We release per-object attribute files with an evaluation tool at \url{https://github.com/lengmo1996/thermal-limits}.
\end{abstract}


\section{Introduction}\label{sec:intro}
\begin{figure}[!t]\centering
  \includegraphics[width=\columnwidth]{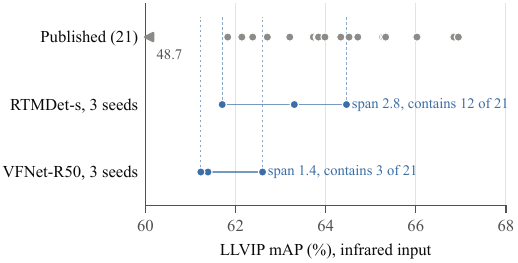}
  \caption{LLVIP mAP of three training runs each of RTMDet-s and VFNet-R50 with different seeds in blue and of the 21 re-evaluated published TIR models in gray. HalluciDet~\cite{medeiros2024hallucidet}, with 48.7 mAP, lies outside the plotted range and is marked by a triangle at the left edge.}\label{fig:teaser}
\end{figure}

\IEEEPARstart{D}{etecting} pedestrians and vehicles reliably in all lighting and weather conditions is a core perception task of intelligent vehicles and roadside monitoring systems. Most of these systems rely on visible-light cameras, whose images degrade in darkness, glare and adverse weather. Thermal infrared (TIR) cameras instead record the long-wave radiation emitted by the objects themselves and therefore remain usable under these conditions~\cite{gade2014thermal,kristo2020weather}. Multispectral detection fuses thermal images with registered visible images and requires a visible camera that remains accurately aligned with the thermal one. TIR object detection uses thermal images alone and thus serves systems without such a camera, and its advances also benefit the thermal stream of multispectral detectors.

Many TIR detection methods extend a detector designed for visible images with a new module or training scheme~\cite{kieu2020tcda,devaguptapu2019borrow,wang2023tirdet,liu2025mdd}, and the improvement over earlier methods is usually reported as a higher overall score from a single training run. Such a score leaves open whether the improvement is larger than the variation between repeated training runs. It also gives no indication of which objects remain undetected or whether the method raises their recall.

The score of one method can vary between repeated training runs by an amount comparable to a published improvement~\cite{bouthillier2021variance,picard2021seed}. Among the many TIR and multispectral detection methods in the literature, only a few report this training variance~\cite{medeiros2024hallucidet,medeiros2024modtr,freqkd2026}. Fig.~\ref{fig:teaser} gives an example on LLVIP, where three runs of one detector with different random seeds span a range of mean average precision (mAP) that contains more than half of the published results. To our knowledge, the training variance of TIR object detection has not yet been measured systematically across benchmarks, detectors and metrics. Later work nevertheless chooses its baselines and components according to the published margins.

The objects that remain undetected can be identified by stratifying recall according to object attributes that are associated with missed detections~\cite{hoiem2012diagnosing}. In general object detection, small object size is a well-known cause of missed detections~\cite{cheng2023sod}, and small objects are frequent in thermal driving benchmarks. For TIR object detection, weak local contrast is another important cause. Because thermal images lack color and fine texture, objects are distinguished from the background mainly by local contrast, which depends on the temperatures of the object and its surroundings. As a result, pedestrians may show weak contrast or even appear darker than the background~\cite{kim2018firtemperature,teutsch2021infrared}, and we refer to the latter as \emph{cold} pedestrians. Several TIR detection methods accordingly introduce saliency or attention modules that emphasize high-contrast regions~\cite{ghose2019saliency,chen2020aedcnn}. However, benchmark evaluations stratify results by object size but not by local contrast. It is therefore unclear whether recall is limited primarily by size or by contrast, and whether such modules benefit objects of weak or reversed contrast. It also remains open whether cold pedestrians are hard to detect only with thermal input, like the pedestrians that are visible in color images but obscured in thermal images~\cite{kim2024causal}, or with visible input as well.

The uncertainties about method comparisons and missed objects raise four questions. How large is the training variance compared with the margins between published methods? Is recall limited by object size or by local contrast on each benchmark? Are cold pedestrians the hardest group for every detector, and is their difficulty specific to thermal input? Do modules that implement published mechanisms improve the quantities they target, and does their mAP change reveal this?

To answer these questions, we conduct a controlled study of TIR object detection on five benchmarks. We train four detectors with three random seeds on the thermal images of three benchmarks and re-evaluate 40 published TIR and multispectral models under one protocol, so that the training variance can be compared with the published margins. To locate the missed objects, we stratify recall by object size and signed local contrast, as well as by occlusion level and time of day where these are annotated. To test whether recall is limited by object size or by local contrast, we train VFNet with and without the stride-4 level P2 of the feature pyramid network (FPN)~\cite{lin2017fpn} on all five benchmarks. P2 represents small objects at a finer resolution and leaves their contrast unchanged, so a gain from P2 indicates that object size is the limit. On KAIST, we also train VFNet with thermal, visible and fused input to test whether the difficulty of cold pedestrians is specific to thermal input. Finally, we add six candidate modules that implement published mechanisms to VFNet one at a time and evaluate each of them on the quantity it targets.

The contributions of this paper are as follows.
\begin{itemize}
  \item We quantify the training variance of TIR object detection across benchmarks, detectors and metrics. Compared with published models re-evaluated under one protocol, this variance can rival the margins between methods.
  \item We analyze the missed objects by size and signed local contrast and reveal that the objects limiting recall differ between benchmarks. Recall is limited mainly by object size on FLIR, CVC-14 and SCUT-FIR, whereas on KAIST it depends on local contrast within every size bin. On KAIST, cold pedestrians are the hardest group for every examined model, and their difficulty is partly specific to thermal input.
  \item We evaluate six candidate modules that implement published mechanisms on the quantities they target and show that an mAP change alone does not reveal whether a module improves the quantity it targets. Each module improves the quantity it targets in at most two of three repeated runs, and a consistent mAP gain can coincide with an almost unchanged targeted quantity.
  \item We release per-object attribute files for the five test sets with an evaluation tool for the attribute-stratified scoring of any detector.
\end{itemize}

The remainder of this paper is organized as follows. Section~\ref{sec:related} reviews related work and Section~\ref{sec:setup} describes the experimental setup. Sections~\ref{sec:rq1} to~\ref{sec:rq4} answer the four questions in turn. Section~\ref{sec:limitations} states the limitations of the study, and Section~\ref{sec:conclusion} concludes the paper.

\section{Related Work}\label{sec:related}
\subsection{Multispectral and TIR Object Detection}
Multispectral pedestrian detection fuses registered visible and thermal images~\cite{hwang2015kaist}. Fusion methods merge features in the middle of the network~\cite{liu2016halfway,konig2017fusionrpn}, weight the modalities by illumination~\cite{li2019iafrcnn,guan2019iatdnn} or combine them through attention~\cite{zhang2019cian,zhang2021gaff,shen2024icafusion} or transformers~\cite{xing2024msdetr,guo2024damsdet}. Other methods add segmentation or multi-label supervision~\cite{li2018msds,zhang2025tfdet,kim2021mlpd,liu2022crossmodal}, compensate for misalignment between the modalities~\cite{zhang2019arcnn,fu2024cfdetr}, balance the modalities~\cite{zhou2020mbnet} or model their uncertainty~\cite{kim2022uncertainty}. MMPedestron~\cite{zhang2024mmpedestron} detects pedestrians across several sensor modalities with a single model. A few studies compare the modalities instead of fusing them. Krotosky and Trivedi~\cite{krotosky2007multimodal} evaluated color, infrared and stereo approaches to pedestrian detection. Gonz{\'a}lez et al.~\cite{gonzalez2016cvc14} contrasted visible with far-infrared cameras by day and at night.

TIR detection methods differ in whether and how they use visible images. Methods that use thermal images alone adapt detectors designed for visible images~\cite{kristo2020weather,jirjees2026ltvyolo,wan2025yolov11rgbt}, propose driving-specific designs~\cite{dai2021tirnet,munir2022underexposure} or emphasize high-contrast regions with saliency maps or attention~\cite{ghose2019saliency,chen2020aedcnn}. Kim et al.~\cite{kim2021cuedrecall} recalled features of large pedestrians from a memory to detect small pedestrians in thermal and visible images. Many methods use visible images only during training. Domain adaptation fine-tunes detectors pretrained on visible images, with preprocessing toward the visible domain~\cite{herrmann2018cnn}, layer-wise adaptation~\cite{kieu2019privacy,kieu2021layerwise} or a day/night auxiliary task~\cite{kieu2020tcda}. Labeled visible images are also translated into pseudo-thermal ones~\cite{guo2019domainadaptive}, aligned adversarially with thermal images~\cite{vs2022metauda}, used for contrastive pretraining~\cite{munir2021sstn} or provided to teacher models in distillation~\cite{liu2025mdd,contrastkd2025,freqkd2026,ranasinghe2026thermaldet}. Other methods recover visible-domain information from the thermal image at test time, using pseudo-visible images~\cite{devaguptapu2019borrow,wang2023tirdet,medeiros2024modtr,medeiros2024hallucidet}, pseudo-visible features~\cite{xie2024hallucination,li2025pseudovisible}, estimated illumination~\cite{li2024ida} or a memory of visible pedestrian features~\cite{hu2023dpmn,park2022associating}. One of our candidate modules is modeled on the saliency and attention modules of TIR detection methods, and another is informative dropout~\cite{shi2020infodrop} from visible-light recognition.

\subsection{Training Variance in Deep Learning}
Bouthillier et al.~\cite{bouthillier2021variance} measured how much data sampling, weight initialization, hyperparameter optimization and other sources contribute to the training variance. Data sampling was the largest of these sources. Picard~\cite{picard2021seed} showed that among many seeds of one image classifier, some runs lie far above or below the mean. Pham et al.~\cite{pham2020variance} found that identical training runs differ in accuracy even at a fixed seed. Among the 225 papers of their literature survey that train deep models, only about one fifth reported more than one run of the same configuration. These studies use image classification and other general machine-learning benchmarks but not object detection. We measure the training variance of TIR object detection both across seeds and at a fixed seed, and we compare it with the margins between published methods.

\subsection{Error Diagnosis by Object Attributes}
Diagnostic studies of object detectors analyze errors by object attributes such as size and occlusion~\cite{hoiem2012diagnosing} or by error type~\cite{bolya2020tide}. For pedestrian detection, the Caltech evaluation~\cite{dollar2012pedestrian} introduced the log-average miss rate (MR) with subsets by scale and occlusion, which KAIST adopted. Zhang et al.~\cite{zhang2016howfar} traced the remaining failures of a strong pedestrian detector to localization errors and confusion with the background. For TIR object detection, Medeiros et al.~\cite{medeiros2026wiseod} benchmarked robustness to synthetic image corruptions on LLVIP and FLIR, with results per corruption type rather than per object.

A further object attribute in thermal images is the contrast to the background, whose variation several studies examined. Olmeda et al.~\cite{olmeda2012contrast} noted that the contrast of a pedestrian depends on the temperatures of the pedestrian and the background, which weakens gradient-based descriptors especially by day, and designed a descriptor that is invariant to brightness and contrast. Kim and Kim~\cite{kim2018firtemperature} showed that brightness mapping and environmental factors can reverse the polarity of pedestrians and proposed temperature-based features for nighttime detection. Teutsch et al.~\cite{teutsch2021infrared} illustrated weak daytime long-wave contrast on KAIST, and Li et al.~\cite{li2024ida} argued that coarse day/night labels cannot model the effect of temperature variation. Kim et al.~\cite{kim2024causal} showed that multispectral detection methods fail on pedestrians who are visible in color but obscured in the thermal image and collected such cases in a separate test set. We stratify recall by object size, occlusion and signed local contrast. Cold pedestrians are thus defined per object within the standard KAIST test set rather than in a separate test set, so that every compatible result file can be scored on these pedestrians.

\section{Experimental Setup}\label{sec:setup}
\subsection{Benchmarks}\label{sec:benchmarks}
We use five benchmarks that differ in scene, time of day and object size, and Table~\ref{tab:data} gives their image resolutions, numbers of test boxes and shares of small test boxes. KAIST~\cite{hwang2015kaist}, FLIR~\cite{flir} and CVC-14~\cite{gonzalez2016cvc14} contain daytime and nighttime driving scenes, SCUT-FIR~\cite{xu2019scut} contains nighttime driving scenes, and LLVIP~\cite{jia2021llvip} contains roadside surveillance scenes recorded mostly in the dark. The providers' train/test partitions are retained. For KAIST we use the sanitized training annotations~\cite{li2018msds} and the improved test annotations~\cite{liu2016halfway}, which correct localization and labeling errors. For LLVIP we use the original test annotations of 2021 rather than the corrected ones of 2023, because the re-evaluated published results were reported on them. On FLIR we evaluate the person, bicycle and car classes, as in prior work~\cite{devaguptapu2019borrow}, and on the other four benchmarks we evaluate only pedestrians. All benchmarks provide 8-bit thermal images, which are given to the detectors as three identical channels.

\begin{table}[!t]\centering\footnotesize
  \caption{Image resolution and test boxes of the five benchmarks. Small: share of test boxes smaller than $32\times32$\,px.}\label{tab:data}
  \begin{tabular}{lccc}\toprule
    Benchmark & Resolution       & Test boxes & Small    \\\midrule
    LLVIP     & 1280$\times$1024 & 7931       & $<$0.1\% \\
    KAIST     & 640$\times$512   & 3390       & 31\%     \\
    FLIR v1.3 & 640$\times$512   & 11682      & 46\%     \\
    CVC-14    & 640$\times$471   & 4328       & 28\%     \\
    SCUT-FIR  & 720$\times$576   & 7066       & 44\%     \\\bottomrule
  \end{tabular}\end{table}

\subsection{Detectors and Implementation Details}\label{sec:detectors}
The reference detector VFNet-R50 is VFNet~\cite{zhang2021vfnet} with an ImageNet-pretrained ResNet-50 and FPN~\cite{lin2017fpn} levels P3--P7 at strides 8 to 128 in MMDetection~\cite{chen2019mmdetection}, and it is used in every experiment. The other three detectors are Faster R-CNN~\cite{ren2015faster} with FPN levels P2--P6 at strides 4 to 64, and DINO~\cite{zhang2023dino} and RTMDet-s~\cite{lyu2022rtmdet}, whose finest feature level has stride 8. They serve to compare the training variance across detectors and to test whether the results on P2 and on cold pedestrians also hold beyond VFNet.

All four detectors are trained with three random seeds on LLVIP, KAIST and FLIR\@. VFNet-R50 is trained with and without P2 on all five benchmarks. VFNet with a Swin-T backbone~\cite{liu2021swin} (VFNet-Swin-T) and Faster R-CNN are trained with and without P2 on FLIR and KAIST to test whether the effect of P2 and the recall of cold pedestrians depend on the backbone or on a two-stage design. FLIR has the largest share of small objects, and the cold pedestrians are analyzed on KAIST\@. Faster R-CNN includes P2 by default, so its variant without P2 serves as its baseline. This variant starts the FPN, the anchors and the RoI feature levels at stride 8, so that its smallest anchor grows from 32 to 64\,px.

All models are trained for 36 epochs with a total batch size of 16 and one multi-scale training pipeline, a variant of the augmentation used for DINO~\cite{zhang2023dino}. The optimizer, schedule and training pipeline with which a detector is trained are called its recipe. Supplementary Section~S1 gives the image counts, hardware, optimizers, schedules and test settings.

For the modality comparison, VFNet-R50 is also trained on KAIST with visible and fused input under the same recipe and seeds. The visible detector uses the registered visible frames and has the same architecture as the thermal detector, so their comparison isolates the input. The fused detector combines two ResNet-50 streams by halfway fusion~\cite{liu2016halfway} and serves as a reference for the two single-input detectors. In tables and figures, TIR, RGB and RGB+TIR denote thermal, visible and fused input, respectively.

The benchmarks provide no validation split besides the test split, so every trained model is evaluated at its final epoch. Inference uses one 640$\times$512 scale without test-time augmentation, so LLVIP images are evaluated at half their original resolution.

We re-evaluate released models of published methods with the evaluators and test annotations used for the trained detectors. The detections of each released model are produced with the input size and post-processing of its authors. On LLVIP, we re-evaluate 21 TIR models, 18 of which are YOLO checkpoints released with YOLOv11-RGBT~\cite{wan2025yolov11rgbt}. On KAIST, we re-evaluate four TIR and 15 multispectral models. Several released models were selected by their authors on all or part of the test set. Supplementary Section~S1 lists the re-evaluated models, names those selected with test images and compares the re-evaluated KAIST miss rates with the published ones.

\subsection{Evaluation Metrics and Object Attributes}\label{sec:metrics}
Detection accuracy is reported as the mAP of the COCO evaluator, which averages the AP over intersection-over-union (IoU) thresholds from 0.5 to 0.95. The variants mAP$_{75}$ and mAP$_S$ are the COCO AP$_{75}$ and AP$_S$. Pedestrian detection is additionally evaluated with the MR of the Caltech protocol~\cite{dollar2012pedestrian}, which averages the miss rate over false positives per image (FPPI) from 0.01 to 1. Unless stated otherwise, the MR is computed on the Reasonable subset of KAIST, which contains pedestrians at least 55\,px tall with no or partial occlusion. The daytime and nighttime MR are computed on the daytime and nighttime images of this subset.

To locate missed objects, we describe each ground-truth box by its size and its local contrast. The size is the square root of the box area, so that it is comparable across the classes of FLIR and agrees with the COCO definition of small objects as boxes below $32\times32$\,px. On KAIST, each pedestrian is also described by its annotated occlusion level (none, partial or heavy) and by the time of day of its image. The local contrast follows the signal-to-clutter ratio of infrared small-target detection~\cite{zhao2022irst} but omits its absolute value, so that its sign gives the contrast polarity of the object. It is defined as
\begin{equation}
  z=\frac{\mu_\text{in}-\mu_\text{ring}}{\sigma_\text{ring}+1},\label{eq:z}
\end{equation}
where $\mu_\text{in}$ is the mean pixel value inside the box and $\mu_\text{ring}$ and $\sigma_\text{ring}$ are the mean and standard deviation in a surrounding ring. The ring extends to a concentric box of twice the width and height of the object box, a ring expansion of $r=0.5$ on each side, and the constant 1 avoids division by zero in uniform surroundings. Because the cameras or the providers rescaled the intensities of the 8-bit images, $z$ measures apparent image contrast rather than a temperature difference.

Objects are grouped by size and by $z$. The four size bins are below 16, 16--32, 32--64 and at least 64\,px. For the breakdown by size and contrast, the objects of each benchmark are divided at the quartiles of their $z$ values into four contrast quartiles. The lowest contrast quartile is called the \emph{low-z quartile}.

The analysis of cold pedestrians depends on the sign of $z$ and compares the same groups across detectors, inputs and benchmarks. It therefore uses four polarity bins with fixed thresholds, namely \emph{cold} ($z\leq-0.1$), \emph{zero} ($-0.1<z\leq0.1$), \emph{warm-low} ($0.1<z\leq0.5$) and \emph{warm-high} ($z>0.5$). On each of the five benchmarks, the polarity bins are evaluated on pedestrians at least 32\,px tall.

Recall is stratified by these attributes. A ground-truth box counts as detected when a detection of the same class overlaps it with an IoU of at least 0.5. For an attribute subset, ground-truth boxes outside the subset are treated as ignore regions, following the Caltech protocol~\cite{dollar2012pedestrian}, so detections of them are not counted as false positives. The breakdowns by size and contrast quartile use a fixed score threshold of 0.3 for all compared models. Recall in the polarity bins is compared across detectors with different score distributions and is therefore measured separately for each model at the score threshold that yields at most 0.1 FPPI\@.

\subsection{Detector Modifications}\label{sec:modifications}
The detector modifications are P2 and six candidate modules. Each of them is added alone to VFNet-R50, so that all modifications share the same baseline. P2 reduces the stride of the finest FPN level from 8 to 4. Because the smallest objects are assigned to this level, they are represented at a finer resolution, whereas the input, the data, the recipe and the contrast of every object remain unchanged.

The six candidate modules test whether mechanisms of published methods, added to a common detector, improve the quantities they target and whether their mAP change reflects this improvement. InfoDrop is used as published, and each of the other five implements one published mechanism in a minimal form, so that it can be tested in isolation. Besides mAP, each module is evaluated on a module-specific metric, which measures the quantity it is designed to improve.

Three modules are evaluated on the recall of cold pedestrians. \emph{InfoDrop}~\cite{shi2020infodrop} masks redundant activations of the ResNet stem during training, which favors object shape. The \emph{thermal focus attention} (focus attention) reweights the backbone features with a box-supervised spatial attention map, like the saliency and attention modules of TIR detection methods~\cite{ghose2019saliency,chen2020aedcnn}. \emph{Polarity-inversion augmentation}, a box-level augmentation~\cite{zoph2020augment}, mirrors the intensities inside pedestrian boxes during training, so that warm pedestrians appear cold. The \emph{local-contrast neck} adds to each FPN level a center-surround feature contrast computed like $z$ in~(\ref{eq:z}) and is evaluated on recall in the low-z quartile. The \emph{wavelet stem} adds the Haar high-pass sub-bands of the stem features to the stem output, as the wavelet downsampling of Wave-ViT~\cite{yao2022wavevit} does, and is evaluated on the recall of objects below 16\,px. The \emph{quality-ranking loss} (ranking loss) reinforces the IoU-aware classification target of VFNet~\cite{zhang2021vfnet} by pulling the scores of the positive samples of an object toward their IoU and is evaluated on mAP$_{75}$.

Every module is trained on KAIST and on a second benchmark, which tests whether its mAP change carries over to other data. For the wavelet stem, this benchmark is FLIR, because KAIST has no evaluated objects below 16\,px and FLIR has the largest share of small objects. The other modules are tested on FLIR or LLVIP\@. The wavelet stem is also combined with P2 on KAIST and FLIR, the only combination of two modifications. Supplementary Section~S5 gives the insertion point and the settings of each module.

\subsection{Statistical Analysis}\label{sec:stats}
In the controlled comparisons of P2, the input modalities and the candidate modules, the compared models share annotations and recipe and differ only in the examined factor. Two such runs with the same seed form a \emph{seed pair}, and the seed pairs are treated as independent replicates. The attribute breakdowns and the comparisons across benchmarks are observational, so their differences are interpreted as associations.

Any difference between models or object groups can also arise from the training run or from the particular test images. For the training run, we report seed means and the range over seeds, the difference between the highest and the lowest value. For the test images, we compute 95\% confidence intervals (CIs) of recall differences with the percentile bootstrap~\cite{efron1993bootstrap}. Because consecutive frames of the test sequences are nearly identical, the bootstrap resamples clusters of images~\cite{field2007clustered}, namely the test sequences or, where sequence information is missing, blocks of consecutive images~\cite{kunsch1989jackknife}. Compared models are evaluated on the same resampled clusters. Supplementary Section~S1 lists the clusters of each benchmark. These CIs do not include the training variance. The effect of a detector modification is therefore judged by its seed pairs and regarded as present only when the changes of all seed pairs agree in sign. The mean change of mAP and of the module-specific metrics is reported with the change of each seed pair or with the number of seed pairs that show a positive change.

\section{Training Variance and Published Margins}\label{sec:rq1}

\begin{table}[!t]\centering\footnotesize
  \caption{Training variance of the four detectors. Parentheses give the range over seeds.}\label{tab:seeds}
  \setlength{\tabcolsep}{2.2pt}\begin{tabular}{lcccc}\toprule
                               & VFNet-R50    & Faster R-CNN & DINO         & RTMDet-s     \\\midrule
    LLVIP mAP                  & 61.74 (1.37) & 58.50 (1.34) & 59.33 (1.01) & 63.16 (2.76) \\
    KAIST mAP                  & 30.21 (0.89) & 28.76 (0.46) & 29.75 (0.69) & 30.23 (0.22) \\
    FLIR mAP                   & 37.62 (0.23) & 38.50 (0.54) & 37.63 (0.58) & 38.36 (0.37) \\\midrule
    KAIST MR$\downarrow$       & 23.94 (3.93) & 22.70 (1.65) & 25.15 (2.83) & 24.80 (0.84) \\
    KAIST MR day$\downarrow$   & 29.97 (6.68) & 28.96 (2.72) & 32.50 (4.75) & 31.70 (0.74) \\
    KAIST MR night$\downarrow$ & 12.20 (0.81) & 11.03 (1.95) & 11.78 (1.55) & 11.62 (0.76) \\\bottomrule
  \end{tabular}\end{table}

This section compares the training variance with the margins between published methods. The variance is measured over three seeds of each of the four detectors on LLVIP, KAIST and FLIR\@. On KAIST, it is also measured over three runs of VFNet-R50 at a fixed seed with thermal and with fused input. The margins are taken on LLVIP and KAIST, the two benchmarks on which released models were re-evaluated.

In Table~\ref{tab:seeds}, the mAP of every detector varies most on LLVIP, by 1.01 to 2.76 points, and by less than one point on KAIST and FLIR\@. The same KAIST runs vary more in MR than in mAP for every detector. VFNet-R50 varies by 0.89 points in mAP but by 3.93 points in MR, the metric that ranks published methods on KAIST, and its daytime MR varies by 6.68 points against 0.81 points at night. The daytime MR of every detector is also more than twice its nighttime MR\@. No detector is the most stable throughout. RTMDet-s varies most in mAP on LLVIP but least in MR on KAIST, whereas VFNet-R50 varies least in mAP on FLIR but most in MR on KAIST\@. The training variance measured for one detector on one benchmark therefore cannot be assumed for another. Supplementary Table~S3 lists the scores of each seed.

\begin{table}[!t]\centering\footnotesize
  \caption{Range of mAP and MR over three runs of VFNet-R50 on KAIST with different seeds and with the same seed.}\label{tab:sameseed}
  \begin{tabular}{llcccc}\toprule
            &         &             & \multicolumn{3}{c}{$\Delta$MR}                \\\cmidrule(lr){4-6}
    Input   & Seeds   & $\Delta$mAP & All                            & Day  & Night \\\midrule
    TIR     & 0, 1, 2 & 0.89        & 3.93                           & 6.68 & 0.81  \\
    TIR     & 0, 0, 0 & 0.52        & 2.54                           & 4.26 & 0.97  \\
    \midrule
    RGB+TIR & 0, 1, 2 & 0.49        & 1.02                           & 0.33 & 2.07  \\
    RGB+TIR & 0, 0, 0 & 0.42        & 1.53                           & 1.81 & 2.92  \\\bottomrule
  \end{tabular}\end{table}
 
Runs with identical configuration and seed also differ, because nondeterministic GPU kernels introduce small numerical differences that training amplifies~\cite{zhuang2022randomness,summers2021nondeterminism}. Table~\ref{tab:sameseed} compares the range over three such runs of VFNet-R50 on KAIST with the range over three seeds. With thermal input, the MR varies by 2.54 points at a fixed seed and by 3.93 points across seeds, and with fused input by 1.53 and 1.02 points. The range at a fixed seed is the larger of the two for four of the eight combinations of input and metric. Fixing the seed therefore does not remove the training variance, so a comparison needs repeated runs even when the seed is fixed. Supplementary Section~S2 names the nondeterministic operations, and Table~S4 lists the scores of these runs.

\begin{table}[!t]\centering\scriptsize
  \caption{KAIST attribute leaderboard. Reas.: Reasonable subset. $^\ast$Trained in this work.}\label{tab:leaderboard}
  \setlength{\tabcolsep}{1.8pt}\begin{tabular}{@{}llcccccccc@{}}\toprule
                                            &         & \multicolumn{6}{c}{MR$\downarrow$} &      &                                                                                                                              \\\cmidrule(lr){3-8}
    Method                                  & Input   & Reas.                              & Cold & Zero & \shortstack{Warm-\\low} & \shortstack{Warm-\\high} & \shortstack{Low\\$z$} & $R_\text{C}$ & \shortstack{$G$,\\unocc.} \\\midrule
    ACF~\cite{hwang2015kaist}               & RGB+TIR & 47.32                              & 84.9 & 74.2 & 72.7                    & 60.8                     & 78.4                  & 12.5         & 19.5                      \\
    Halfway Fusion~\cite{liu2016halfway}    & RGB+TIR & 25.75                              & 72.3 & 53.5 & 54.6                    & 41.4                     & 60.1                  & 28.8         & 15.8                      \\
    Fusion RPN+BF~\cite{konig2017fusionrpn} & RGB+TIR & 18.29                              & 72.5 & 55.4 & 55.2                    & 43.8                     & 61.7                  & 26.1         & 17.1                      \\
    IAF R-CNN~\cite{li2019iafrcnn}          & RGB+TIR & 15.73                              & 66.5 & 44.6 & 47.7                    & 37.4                     & 52.0                  & 31.5         & 14.1                      \\
    IATDNN+IAMSS~\cite{guan2019iatdnn}      & RGB+TIR & 14.95                              & 68.9 & 44.2 & 49.7                    & 40.7                     & 54.5                  & 31.5         & 9.4                       \\
    VFNet-R50$^\ast$                        & RGB+TIR & 14.63                              & 60.9 & 43.0 & 40.7                    & 27.7                     & 48.3                  & 34.8         & 21.4                      \\
    CIAN~\cite{zhang2019cian}               & RGB+TIR & 14.12                              & 57.3 & 31.6 & 37.6                    & 27.2                     & 42.8                  & 40.8         & 17.0                      \\
    MSDS-RCNN~\cite{li2018msds}             & RGB+TIR & 11.34                              & 56.7 & 35.3 & 36.3                    & 27.3                     & 41.3                  & 40.8         & 15.8                      \\
    AR-CNN~\cite{zhang2019arcnn}            & RGB+TIR & 9.34                               & 56.4 & 34.9 & 35.8                    & 27.1                     & 41.8                  & 43.5         & 14.4                      \\
    MBNet~\cite{zhou2020mbnet}              & RGB+TIR & 8.13                               & 53.3 & 32.1 & 34.9                    & 23.6                     & 40.0                  & 42.9         & 14.0                      \\
    MLPD~\cite{kim2021mlpd}                 & RGB+TIR & 7.58                               & 51.6 & 30.8 & 31.8                    & 21.0                     & 36.9                  & 45.1         & 14.8                      \\
    ICAFusion~\cite{shen2024icafusion}      & RGB+TIR & 7.34                               & 34.1 & 22.6 & 23.8                    & 16.2                     & 27.4                  & 65.8         & 7.7                       \\
    GAFF~\cite{zhang2021gaff}               & RGB+TIR & 6.48                               & 40.4 & 23.0 & 28.4                    & 19.4                     & 31.0                  & 56.0         & 12.6                      \\
    MS-DETR~\cite{xing2024msdetr}           & RGB+TIR & 6.13                               & 35.7 & 22.7 & 21.2                    & 14.6                     & 26.4                  & 60.3         & 9.7                       \\
    ProbEn~\cite{chen2022proben}            & RGB+TIR & 5.14                               & 42.0 & 21.3 & 24.3                    & 15.9                     & 28.4                  & 52.7         & 14.2                      \\
    TFDet~\cite{zhang2025tfdet}             & RGB+TIR & 4.75                               & 50.4 & 30.5 & 29.7                    & 19.8                     & 35.5                  & 46.7         & 20.5                      \\
    VFNet-R50$^\ast$                        & RGB     & 30.09                              & 72.1 & 54.5 & 53.8                    & 49.2                     & 60.5                  & 26.3         & 8.8                       \\
    FreqKD~\cite{freqkd2026}                & TIR     & 33.97                              & 69.4 & 59.1 & 57.9                    & 47.8                     & 62.7                  & 27.2         & 5.1                       \\
    DINO$^\ast$                             & TIR     & 25.15                              & 70.3 & 58.1 & 52.0                    & 35.4                     & 61.0                  & 26.3         & 26.0                      \\
    VFNet-R50$^\ast$                        & TIR     & 23.94                              & 73.2 & 56.1 & 53.1                    & 36.5                     & 61.7                  & 23.0         & 30.0                      \\
    Faster R-CNN$^\ast$                     & TIR     & 22.70                              & 68.2 & 53.0 & 49.4                    & 34.5                     & 57.4                  & 31.5         & 26.3                      \\
    TC Det~\cite{kieu2020tcda}              & TIR     & 21.50                              & 68.6 & 54.2 & 47.7                    & 37.0                     & 56.3                  & 23.4         & 27.0                      \\
    ProbEn (thermal)~\cite{chen2022proben}  & TIR     & 19.39                              & 59.1 & 50.1 & 42.7                    & 29.1                     & 50.7                  & 35.9         & 25.8                      \\
    IDA~\cite{li2024ida}                    & TIR     & 16.76                              & 59.7 & 42.5 & 39.1                    & 24.8                     & 47.4                  & 40.2         & 21.7                      \\
    \bottomrule\end{tabular}\end{table}
 
The range over seeds covers margins between published models on LLVIP and, with fused input, on KAIST\@. In Fig.~\ref{fig:teaser}, the three RTMDet-s runs span 2.76 mAP on LLVIP and cover 12 of the 21 published TIR models, and the VFNet-R50 runs span 1.37 mAP and cover three. On KAIST, most of the re-evaluated published methods use fused input, and the MR of VFNet-R50 with fused input in Table~\ref{tab:sameseed} varies by 1.02 points across seeds. This range exceeds the margin of the detector to either of its two neighboring published methods in Table~\ref{tab:leaderboard}. With thermal input, no published TIR model lies within the seed range of a trained detector on KAIST\@.

\answer{The training variance of TIR object detection can thus rival the margins between published methods, so a margin of this size can be attributed to a method only if the compared methods are trained repeatedly.}

\begin{figure}[!t]\centering
  \includegraphics[width=\columnwidth]{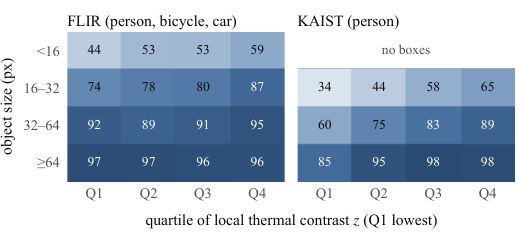}
  \caption{Recall (\%) of VFNet-R50 by object size and quartile of the signed local contrast $z$, mean over three seeds. The KAIST test set contains no evaluated boxes below 16\,px.}\label{fig:anatomy}
\end{figure}

\section{Recall by Object Size and Local Contrast}\label{sec:rq2}
This section tests whether recall on each benchmark is limited by object size or by local contrast. Recall is first broken down by both attributes on FLIR and KAIST, which shows which objects are missed. Whether object size causes these misses is then tested by adding the stride-4 feature level P2\@. For KAIST, a visibility audit examines whether the missed low-contrast pedestrians are visible in the thermal image.

\subsection{Breakdown by Size and Contrast}

Fig.~\ref{fig:anatomy} shows that recall rises with object size on both FLIR and KAIST but depends on contrast in different ways. On FLIR, recall varies with contrast only for objects below 32\,px, and larger objects are detected at almost every contrast level. On KAIST, recall rises with contrast in every size bin, from 34\% in the low-z quartile to 65\% in the highest quartile for 16--32\,px pedestrians, and even pedestrians of at least 64\,px are detected less often at low contrast.

\subsection{Test of the Size Explanation}

P2 tests the size explanation, because it represents an object of 16\,px by four instead of two feature cells per side and leaves its contrast unchanged. If object size limits recall, P2 should raise the recall of small objects, and if contrast limits it, as the breakdown suggests for KAIST, P2 should leave it unchanged.

\begin{figure}[!t]\centering
  \includegraphics[width=\columnwidth]{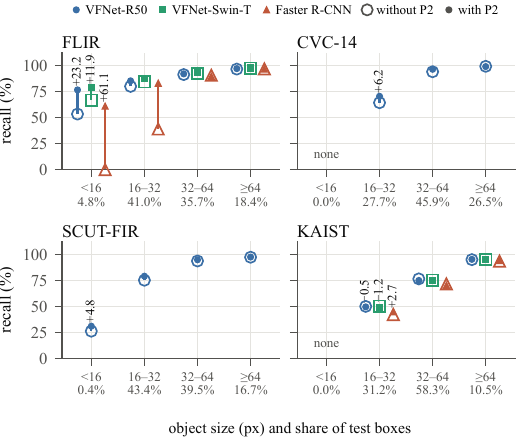}
  \caption{Recall (\%) by object size without and with P2, mean over three seeds. Vertical labels give the change in points in the smallest populated size bin, and tick labels give each bin's share of test boxes.}\label{fig:resolution}
\end{figure}

\begin{figure*}[!t]\centering
  \includegraphics[width=\textwidth]{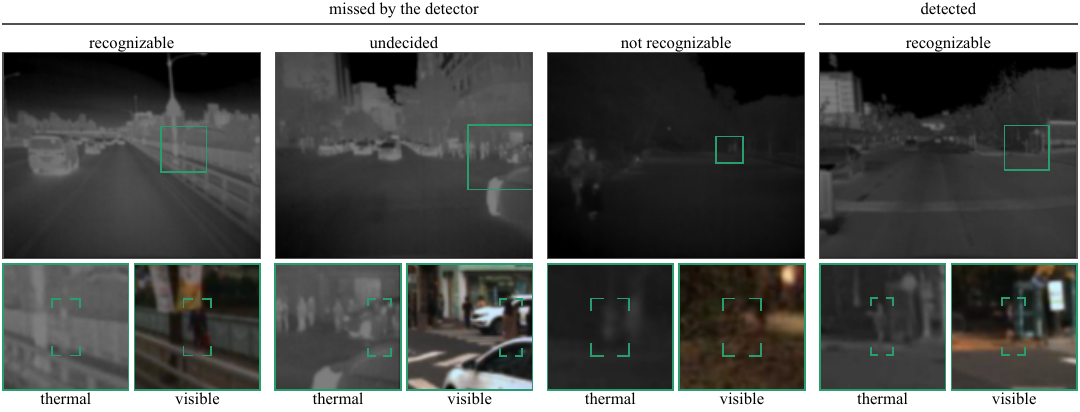}
  \caption{One example for each outcome of the visibility audit of KAIST test pedestrians in the low-z quartile. The bottom row enlarges the outlined region in the thermal and in the registered visible image, with corner ticks marking the annotated box. The annotator saw only the thermal crops. Each example has the most frequent label and the $z$ closest to the median of its outcome.}\label{fig:audit}
\end{figure*}

On FLIR, CVC-14 and SCUT-FIR, the recall in Fig.~\ref{fig:resolution} follows the prediction for object size. Objects below 32\,px have the lowest recall, and P2 raises it with every examined detector, below 16\,px on FLIR by 23.2 points with VFNet-R50 and by 11.9 points with VFNet-Swin-T\@. The gain shrinks with object size and vanishes for objects of at least 64\,px, so it stems from the finer resolution rather than from added capacity. The still larger gain of Faster R-CNN also reflects its anchor sizes, because without P2 its smallest anchor of 64\,px overlaps objects below 16\,px too little to be assigned as a positive training sample.

On KAIST, recall does not follow the prediction for object size. Pedestrians of 16--32\,px also have the lowest recall, but P2 changes it by only $-1.2$ to $+2.7$ points across the three detectors, whereas it rises in the same size bin on the other three benchmarks. The feature resolution is therefore not what limits the recall of small pedestrians on KAIST\@.

The mAP changes agree with this pattern. Supplementary Section~S3 and Table~S5 give the mAP without and with P2, which rises in every seed pair on FLIR, CVC-14 and SCUT-FIR but not on KAIST or on LLVIP\@. In Table~\ref{tab:data}, almost no LLVIP test box is smaller than 32\,px.

\subsection{Visibility of Missed Low-Contrast Pedestrians}

Another possible explanation for the low recall at low contrast on KAIST is that the thermal image does not show the missed pedestrians at all. A visibility audit tests this explanation. With the contrast and the detection status hidden, one annotator inspected 30 pedestrians of the low-z quartile that the VFNet-R50 runs of seeds 0 and 1 both missed and 15 pedestrians of the same quartile that both runs detected. Of the 30 missed pedestrians, 12 were recognizable, three were not and the remaining 15 could not be judged, whereas all 15 detected pedestrians were recognizable. Nine of the 12 recognizable missed pedestrians were labeled faint, meaning recognizable only after careful inspection, and 11 of the 15 detected ones were labeled clear. Fig.~\ref{fig:audit} shows one example of each outcome. Within one contrast quartile, the detector thus finds the clearly visible pedestrians and misses the faint ones, and at least 12 of the 30 missed pedestrians are recognizable in the thermal image. Supplementary Section~S3 describes the sampling and the label definitions, and Table~S6 lists these labels and those of 15 detected high-contrast test pedestrians.

\answer{Recall is therefore limited mainly by object size on FLIR, CVC-14 and SCUT-FIR and by local contrast on KAIST\@. Part of the low-contrast pedestrians missed there is recognizable in the thermal image, so the image contains information that the detector does not use.}

\section{Cold Pedestrians across Detectors and Inputs}\label{sec:rq3}
This section examines whether cold pedestrians are the hardest group for every detector and whether their difficulty is specific to thermal input. The analysis centers on KAIST, for which the released models of published methods can be scored on the same cold pedestrians and registered visible images allow the inputs to be compared under one recipe. The other four benchmarks show whether the disadvantage of cold pedestrians is specific to KAIST\@.

Cold pedestrians account for 189 (5.6\%) of the 3390 evaluated KAIST test pedestrians. The low-z quartile therefore mixes them with pedestrians of weak contrast, and they are analyzed separately. The polarity analysis uses the pedestrians at least 32\,px tall, 184 of whom are cold. Supplementary Table~S7 gives the counts and shares of every polarity bin.

The difficulty of cold pedestrians and its dependence on the input are quantified by two differences of recall at FPPI 0.1. The \emph{polarity gap} $G=R_\text{W}-R_\text{C}$ of a model is its warm-high recall $R_\text{W}$ minus its cold recall $R_\text{C}$. The \emph{excess thermal gap} is the polarity gap with thermal input minus the polarity gap with visible input of the same detector,
\begin{equation}
  \Delta_\text{exc}=G^\text{TIR}-G^\text{RGB},\label{eq:excess}
\end{equation}
where TIR and RGB denote thermal and visible input.

\subsection{Comparison across Detectors and Benchmarks}
\begin{table}[!t]\centering\scriptsize
  \caption{Polarity gap $G$ across benchmarks and detectors. Train cold: share (\%) of cold pedestrians among the training pedestrians.}\label{tab:benchgap}
  \setlength{\tabcolsep}{4pt}\begin{tabular}{llrrrl}\toprule
    Benchmark & Detector        & Train cold & $R_\text{C}$ & $R_\text{W}$ & $G$ {\tiny[95\% CI]}      \\\midrule
    CVC-14    & VFNet-R50       & 30.2       & 62.8         & 71.9         & 9.1 {\tiny[$-$6.3, 23.6]} \\
    FLIR      & VFNet-R50       & 16.5       & 54.3         & 73.5         & 19.2 {\tiny[11.6, 25.4]}  \\
    SCUT-FIR  & VFNet-R50       & 5.5        & 69.6         & 83.7         & 14.1 {\tiny[6.4, 24.7]}   \\
    LLVIP     & VFNet-R50       & 4.3        & 87.3         & 96.1         & 8.8 {\tiny[5.8, 11.7]}    \\
    \midrule
    KAIST     & VFNet-R50       & 3.4        & 23.0         & 62.1         & 39.1 {\tiny[27.1, 52.4]}  \\
    KAIST     & RTMDet-s        & 3.4        & 22.5         & 61.3         & 38.9 {\tiny[23.5, 55.1]}  \\
    KAIST     & VFNet-Swin-T    & 3.4        & 25.4         & 64.3         & 38.9 {\tiny[24.4, 52.8]}  \\
    KAIST     & VFNet-Swin-T+P2 & 3.4        & 27.2         & 64.2         & 37.0 {\tiny[20.3, 53.0]}  \\
    \bottomrule\end{tabular}\end{table}
 On KAIST, the cold bin has the highest MR of the four polarity bins in every model of Table~\ref{tab:leaderboard}, which evaluates 19 published and five trained models on the same cold pedestrians. Its MR is even higher than that of the low-z quartile, which is restricted to pedestrians at least 32\,px tall for this comparison. Occlusion affects 46\% of the cold and 17\% of the warm-high pedestrians, but the polarity gap $G$ among unoccluded pedestrians in the last column remains positive for every model. Supplementary Table~S8 gives the recall of each polarity bin among unoccluded pedestrians.

On KAIST, the polarity gap changes little with the detector, the backbone or P2. In Table~\ref{tab:benchgap}, VFNet-R50 with thermal input detects 23.0\% of the cold and 62.1\% of the warm-high pedestrians at FPPI 0.1, a gap $G$ of 39.1 points. The gap is 38.9 points with RTMDet-s and with VFNet-Swin-T and 37.0 points when P2 is added to VFNet-Swin-T\@. Among unoccluded pedestrians, the gap in Table~\ref{tab:leaderboard} is 26.3 points with Faster R-CNN and 26.0 points with DINO against 30.0 points with VFNet-R50. Supplementary Table~S9 gives the paired differences between the detectors of Table~\ref{tab:benchgap} in every polarity bin together with their CIs.

Cold pedestrians are also detected less often than warm-high pedestrians on the other four benchmarks, but the gap is far smaller there. Their polarity gap $G$ ranges from 8.8 points on LLVIP to 19.2 points on FLIR, and none of the four CIs overlaps that of VFNet-R50 on KAIST\@. The gap is not ordered by the share of cold pedestrians among the training pedestrians, which is 30.2\% on CVC-14 and 3.4\% on KAIST but also 4.3\% on LLVIP, the benchmark with the smallest gap.

\subsection{Effect of Input Modality}

Among the models of Table~\ref{tab:leaderboard}, those with thermal input tend to have the widest polarity gap. For unoccluded pedestrians, $G$ in the last column is at least 21.7 points for six of the seven models with thermal input, at most 21.4 points for the 16 models with fused input and 8.8 points for the model with visible input. These models also differ in architecture and training, however, so the effect of the input is measured with VFNet-R50 trained on KAIST under one recipe with thermal, visible or fused input.

\begin{table}[!t]\centering\small
  \caption{Excess thermal gap $\Delta_\text{exc}$ on KAIST by time of day and occlusion. $n_\text{C}$: number of cold pedestrians.}\label{tab:regimes}
  \setlength{\tabcolsep}{2pt}\begin{tabular}{lrrrrrl}\toprule
    Subset          & $n_\text{C}$ & $R_\text{C}^\text{TIR}$ & $R_\text{W}^\text{TIR}$ & $R_\text{C}^\text{RGB}$ & $R_\text{W}^\text{RGB}$ & $\Delta_\text{exc}$ [95\% CI] \\\midrule
    All images      & 184          & 23.0                    & 62.1                    & 26.3                    & 50.6                    & $+14.7$ $[4.6, 27.7]$         \\
    Day images      & 172          & 19.6                    & 55.7                    & 25.8                    & 58.6                    & $+3.3$ $[-1.1, 11.4]$         \\
    Day, unoccluded & 93           & 31.5                    & 58.6                    & 45.5                    & 62.4                    & $+10.2$ $[1.9, 19.9]$         \\
    Day, occluded   & 79           & 5.5                     & 45.1                    & 2.5                     & 44.4                    & $-2.3$ $[-12.1, 10.0]$        \\
    \bottomrule\end{tabular}\end{table}
 Under one recipe, the polarity gap is also wider with thermal than with visible input. Over all KAIST test images in Table~\ref{tab:regimes}, the thermal and the visible model detect a similar share of the cold pedestrians, but the thermal model detects more warm-high pedestrians. The excess thermal gap $\Delta_\text{exc}$ defined in~(\ref{eq:excess}) is therefore $+14.7$ points. Much of this excess stems from the nighttime images, which contain few cold pedestrians. The visible model misses many warm-high pedestrians in these images, which narrows its polarity gap over all images. In daytime images, $\Delta_\text{exc}$ is $+3.3$ points, and it is confined to unoccluded pedestrians. Of the unoccluded cold pedestrians in daytime images, the thermal model detects 31.5\% and the visible model 45.5\%, and their $\Delta_\text{exc}$ is $+10.2$ points, whereas occluded cold pedestrians are rarely detected with either input. Supplementary Tables~S10 and~S11 give the excess thermal gap for nine polarity definitions, for strata by pedestrian height and occlusion and for the nighttime images, and it is positive for each of the nine definitions.

\begin{figure}[!t]\centering
  \includegraphics[width=\columnwidth]{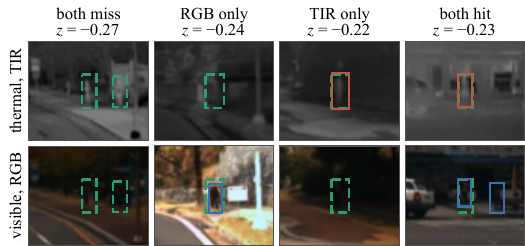}
  \caption{Unoccluded daytime cold pedestrians at least 48\,px tall on KAIST, with ground truth in dashed green and the detections of the seed-0 models at FPPI 0.1 in red and blue. Of these 60, both models miss 21, only the visible model detects 15, only the thermal model detects six and both detect 18. Each column shows the example closest to the median $z$ of its outcome.}\label{fig:qualitative}
\end{figure}

Adding the visible image raises the recall of cold pedestrians and narrows the polarity gap mainly among unoccluded pedestrians. The thermal and the visible model detect different cold pedestrians, and among those counted in Fig.~\ref{fig:qualitative}, more are detected by only one of the two models than by both. Fusion raises cold recall from 23.0\% to 34.8\% in Table~\ref{tab:leaderboard}. Over all pedestrians, the polarity gap is only 3.3 points narrower than with thermal input (95\% CI $[-0.7, 10.9]$), whereas among unoccluded pedestrians it narrows from 30.0 to 21.4 points. Supplementary Table~S12 gives the mAP, the MR and the cold and warm-high recall of VFNet-R50 with the three inputs.

\answer{Cold pedestrians are thus the hardest group on KAIST for every examined model, and their polarity gap changes little with the detector, whereas the other four benchmarks show a smaller gap. Their disadvantage is only partly specific to thermal input, which by day widens the gap only for unoccluded pedestrians.}

\section{Candidate Modules and Their Targets}\label{sec:rq4}

This section tests whether mechanisms of published methods improve the quantities they target and whether the mAP change of a module reveals this effect. Six candidate modules, one evaluated on small objects, one on low-contrast objects, three on cold pedestrians and one on box quality, are compared with baseline runs of the same seeds on their module-specific metric and on mAP\@.

\subsection{Effect on Module-Specific Metrics}
\begin{table}[!tb]\centering\scriptsize
  \caption{Change from adding each detector modification to VFNet-R50. $n_\uparrow$: number of the three seed pairs with a positive change.}\label{tab:modules}
  \setlength{\tabcolsep}{3pt}\begin{tabular}{lrclrclrc}\toprule
                            & \multicolumn{2}{c}{KAIST} & \multicolumn{3}{c}{Second benchmark} & \multicolumn{3}{c}{Module-specific metric}                                                                     \\\cmidrule(lr){2-3}\cmidrule(lr){4-6}\cmidrule(lr){7-9}
    Module                  & $\Delta$mAP               & $n_\uparrow$                         &                                            & $\Delta$mAP & $n_\uparrow$ &            & $\Delta$ & $n_\uparrow$ \\\midrule
    InfoDrop                & $-1.16$                   & 0                                    & LLVIP                                      & $-0.70$     & 0            & Cold       & $-2.5$   & 0            \\
    Focus attention         & $+0.28$                   & 2                                    & LLVIP                                      & $-0.67$     & 0            & Cold       & $+2.0$   & 2            \\
    Ranking loss            & $-0.01$                   & 2                                    & LLVIP                                      & $+0.07$     & 1            & mAP$_{75}$ & $-0.76$  & 1            \\
    \midrule
    Local-contrast neck     & $+0.25$                   & 2                                    & FLIR                                       & $-0.03$     & 2            & Low-z      & $+1.2$   & 2            \\
    Polarity-inversion aug. & $+0.27$                   & 2                                    & FLIR                                       & $-0.73$     & 0            & Cold       & $-2.0$   & 1            \\
    Wavelet stem            & $+0.02$                   & 1                                    & FLIR                                       & $+0.33$     & 3            & $<$16\,px  & $+0.5$   & 2            \\
    \midrule
    P2 + wavelet            & $+0.88$                   & 3                                    & FLIR                                       & $+2.21$     & 3            & Cold       & $-3.6$   & 0            \\
    P2 (reference)          & $+0.46$                   & 2                                    & FLIR                                       & $+2.28$     & 3            & $<$16\,px  & $+23.2$  & --           \\
    \bottomrule\end{tabular}\end{table}
 The wavelet stem, which preserves high-frequency detail, does not consistently raise the recall of small objects. In Table~\ref{tab:modules}, it raises FLIR recall below 16\,px by only 0.5 points and in two of the three seed pairs, whereas P2 raises it by 23.2 points. Adding the wavelet stem to P2 does not raise the FLIR mAP of P2 either, so for small objects the feature resolution matters more than the detail that the stem preserves.

The local-contrast neck, which adds center-surround contrast to the feature pyramid, does not consistently raise the recall of low-contrast objects. It raises recall in the low-z quartile on KAIST by 1.2 points on average, but in only two of the three seed pairs.

Each of the three modules evaluated on cold pedestrians raises their recall in at most two of the three seed pairs. InfoDrop, which biases the backbone toward object shape, lowers cold recall in all three seed pairs, and polarity-inversion augmentation, which adds synthetic cold pedestrians to the training data, lowers it in two. The focus attention raises cold recall on average, but in only two of the three seed pairs.

The ranking loss, which targets box quality rather than a group of objects, does not improve localization either. It lowers KAIST mAP$_{75}$ by 0.76 points on average and raises it in only one of the three seed pairs.

\subsection{Effect on mAP}
Most mAP changes of the six modules in Table~\ref{tab:modules} lie within the training variance. On KAIST, the changes of five modules are smaller than the 0.89-point range of the baseline across seeds in Table~\ref{tab:seeds} and differ in sign between seed pairs. Only InfoDrop changes mAP in every seed pair, by lowering it. On the second benchmark, the three modules evaluated on cold pedestrians lower mAP in every seed pair, and only the wavelet stem raises it in every seed pair.

The mAP change of a module alone does not reveal its effect on the module-specific metric or on the hardest objects. The wavelet stem, the only module with a consistent mAP gain on FLIR, barely changes the recall below 16\,px that it targets. Combined with P2, it raises KAIST mAP in every seed pair but lowers the recall of cold pedestrians, the hardest group on KAIST, in every seed pair. Supplementary Table~S14 lists the change of each seed pair in mAP and in the module-specific metric for every module.

\answer{Each of the six modules improves the quantity it targets in at most two of the three seed pairs, and a consistent mAP gain can coincide with an almost unchanged targeted quantity. The mAP change of a module therefore does not indicate its effect on the quantity it targets, which needs to be measured directly over repeated runs.}

\section{Limitations}\label{sec:limitations}
The evidence of this study is bounded by the training runs and the test data. Three seeds do not resolve effects smaller than the training variance, and the cluster-bootstrap CIs rest on a small number of clusters. The modality comparison relies on a single detector and on 184 cold test pedestrians on KAIST, nearly half of whom appear in two sequences. Local contrast and polarity are derived from 8-bit images, whose normalization differs between benchmarks, rather than from temperatures, so the polarity gap should be compared across benchmarks with caution.

The examined modifications cover a limited part of the design space. The size explanation is tested with P2 alone, and the candidate modules implement single published mechanisms, so the results do not assess the complete published methods. Foundation models for thermal or infrared--visible images~\cite{maheshwari2026anythermal,mao2025univ}, vision--language models~\cite{shrivastava2026thermeval} and adverse weather are left to future work.

\section{Conclusion}\label{sec:conclusion}
This paper presented a controlled study of TIR object detection on five benchmarks. The training variance can rival the margins between published methods, so a margin of this size from one training run cannot be attributed to the method. The objects that limit recall differ between benchmarks. On FLIR, CVC-14 and SCUT-FIR, they are small objects, whereas on KAIST recall rises with local contrast at every object size. Part of the missed low-contrast pedestrians is recognizable in the thermal image, so the image contains information that the detector does not use. Cold pedestrians are the hardest group on KAIST for every examined model, and their disadvantage is only partly specific to thermal input. Each of the six candidate modules improves the quantity it targets in at most two of the three seed pairs, and the mAP change of a module does not indicate its effect on that quantity. We therefore recommend that TIR detection methods be compared by the mean and range of each metric over at least three training runs and by recall stratified by object size and local contrast. For systems that rely on a TIR camera, the recall of cold pedestrians needs separate evaluation.

\section*{Data and Code Availability}
The per-object attribute files, the labels of the visibility audit, the SCUT-FIR training-subset list, the evaluation tool, configuration files and cached predictions are available at \url{https://github.com/lengmo1996/thermal-limits}. For every annotated test object, the attribute files give the box size, the local contrast $z$, the polarity bin and the contrast quartile and, where available, the occlusion level, the time of day and the test sequence. They are indexed by the annotation identifiers of the providers' files, contain no images or boxes and refer to the original LLVIP test annotations of 2021. The evaluation tool reads KAIST or COCO result files and reports the official metrics together with the MR and the recall at FPPI 0.1 of each attribute subset. Any detector with a compatible result file can thus be scored on these subsets without retraining.

\IEEEtriggeratref{70}
\microtypesetup{protrusion=true,expansion=true}
\bibliographystyle{IEEEtran}

\begin{thebibliography}{10}
\providecommand{\url}[1]{#1}
\csname url@samestyle\endcsname
\providecommand{\newblock}{\relax}
\providecommand{\bibinfo}[2]{#2}
\providecommand{\BIBentrySTDinterwordspacing}{\spaceskip=0pt\relax}
\providecommand{\BIBentryALTinterwordstretchfactor}{4}
\providecommand{\BIBentryALTinterwordspacing}{\spaceskip=\fontdimen2\font plus
\BIBentryALTinterwordstretchfactor\fontdimen3\font minus
  \fontdimen4\font\relax}
\providecommand{\BIBforeignlanguage}[2]{{\expandafter\ifx\csname l@#1\endcsname\relax
\typeout{** WARNING: IEEEtran.bst: No hyphenation pattern has been}\typeout{** loaded for the language `#1'. Using the pattern for}\typeout{** the default language instead.}\else
\language=\csname l@#1\endcsname
\fi
#2}}
\providecommand{\BIBdecl}{\relax}
\BIBdecl

\bibitem{medeiros2024hallucidet}
H.~R. Medeiros, F.~A. {Guerrero Pe{\~n}a}, M.~Aminbeidokhti, T.~Dubail,
  E.~Granger, and M.~Pedersoli, ``{HalluciDet}: Hallucinating {RGB} modality
  for person detection through privileged information,'' in \emph{Proc.
  IEEE/CVF Winter Conf. Appl. Comput. Vis. (WACV)}, 2024, pp. 1444--1453.

\bibitem{gade2014thermal}
R.~Gade and T.~B. Moeslund, ``Thermal cameras and applications: A survey,''
  \emph{Mach. Vis. Appl.}, vol.~25, no.~1, pp. 245--262, 2014.

\bibitem{kristo2020weather}
M.~Kri{\v{s}}to, M.~Iva{\v{s}}i{\'c}-Kos, and M.~Pobar, ``Thermal object
  detection in difficult weather conditions using {YOLO},'' \emph{IEEE Access},
  vol.~8, pp. 125\,459--125\,476, 2020.

\bibitem{kieu2020tcda}
M.~Kieu, A.~D. Bagdanov, M.~Bertini, and A.~del Bimbo, ``Task-conditioned
  domain adaptation for pedestrian detection in thermal imagery,'' in
  \emph{Proc. Eur. Conf. Comput. Vis. (ECCV)}, ser. Lecture Notes in Computer
  Science, vol. 12367, 2020, pp. 546--562.

\bibitem{devaguptapu2019borrow}
C.~Devaguptapu, N.~Akolekar, M.~M. Sharma, and V.~N. Balasubramanian, ``Borrow
  from anywhere: Pseudo multi-modal object detection in thermal imagery,'' in
  \emph{Proc. IEEE/CVF Conf. Comput. Vis. Pattern Recognit. Workshops (CVPRW)},
  2019, pp. 1029--1038.

\bibitem{wang2023tirdet}
Z.~Wang, F.~Colonnier, J.~Zheng, J.~Acharya, W.~Jiang, and K.~Huang,
  ``{TIRDet}: Mono-modality thermal infrared object detection based on prior
  thermal-to-visible translation,'' in \emph{Proc. ACM Int. Conf. Multimedia},
  2023, pp. 2663--2672.

\bibitem{liu2025mdd}
Y.~Liu and L.~Zhang, ``Multimodal decomposed distillation with instance
  alignment and uncertainty compensation for thermal object detection,'' in
  \emph{Proc. ACM Int. Conf. Multimedia}, 2025, pp. 2294--2303.

\bibitem{bouthillier2021variance}
X.~Bouthillier \emph{et~al.}, ``Accounting for variance in machine learning
  benchmarks,'' in \emph{Proc. Mach. Learn. Syst. (MLSys)}, vol.~3, 2021, pp.
  747--769.

\bibitem{picard2021seed}
D.~Picard, ``torch.manual\_seed(3407) is all you need: On the influence of
  random seeds in deep learning architectures for computer vision,''
  \emph{arXiv:2109.08203}, 2021.

\bibitem{medeiros2024modtr}
H.~R. Medeiros, M.~Aminbeidokhti, F.~A. {Guerrero Pe{\~n}a}, D.~Latortue,
  E.~Granger, and M.~Pedersoli, ``Modality translation for object detection
  adaptation without forgetting prior knowledge,'' in \emph{Proc. Eur. Conf.
  Comput. Vis. (ECCV)}, ser. Lecture Notes in Computer Science, vol. 15147,
  2024, pp. 51--68.

\bibitem{freqkd2026}
K.~Thaker, V.~Narayanan, A.~Abu-Raddaha, and S.~Rawashdeh, ``Match the
  amplitude, not the layout: Phase-aware distillation from {RGB} foundation
  models to infrared detection,'' \emph{arXiv:2606.11572v2}, 2026.

\bibitem{hoiem2012diagnosing}
D.~Hoiem, Y.~Chodpathumwan, and Q.~Dai, ``Diagnosing error in object
  detectors,'' in \emph{Proc. Eur. Conf. Comput. Vis. (ECCV)}, ser. Lecture
  Notes in Computer Science, vol. 7574, 2012, pp. 340--353.

\bibitem{cheng2023sod}
G.~Cheng \emph{et~al.}, ``Towards large-scale small object detection: Survey
  and benchmarks,'' \emph{IEEE Trans. Pattern Anal. Mach. Intell.}, vol.~45,
  no.~11, pp. 13\,467--13\,488, 2023.

\bibitem{kim2018firtemperature}
T.~Kim and S.~Kim, ``Pedestrian detection at night time in {FIR} domain:
  Comprehensive study about temperature and brightness and new benchmark,''
  \emph{Pattern Recognit.}, vol.~79, pp. 44--54, 2018.

\bibitem{teutsch2021infrared}
M.~Teutsch, A.~D. Sappa, and R.~I. Hammoud, \emph{Computer Vision in the
  Infrared Spectrum: Challenges and Approaches}, ser. Synthesis Lectures on
  Computer Vision.\hskip 1em plus 0.5em minus 0.4em\relax Morgan \& Claypool,
  2021, no.~19.

\bibitem{ghose2019saliency}
D.~Ghose, S.~M. Desai, S.~Bhattacharya, D.~Chakraborty, M.~Fiterau, and
  T.~Rahman, ``Pedestrian detection in thermal images using saliency maps,'' in
  \emph{Proc. IEEE/CVF Conf. Comput. Vis. Pattern Recognit. Workshops (CVPRW)},
  2019, pp. 988--997.

\bibitem{chen2020aedcnn}
Y.~Chen and H.~Shin, ``Pedestrian detection at night in infrared images using
  an attention-guided encoder-decoder convolutional neural network,''
  \emph{Appl. Sci.}, vol.~10, no.~3, p. 809, 2020.

\bibitem{kim2024causal}
T.~Kim, S.~Shin, Y.~Yu, H.~G. Kim, and Y.~M. Ro, ``Causal mode multiplexer: A
  novel framework for unbiased multispectral pedestrian detection,'' in
  \emph{Proc. IEEE/CVF Conf. Comput. Vis. Pattern Recognit. (CVPR)}, 2024, pp.
  26\,784--26\,793.

\bibitem{lin2017fpn}
T.-Y. Lin, P.~Doll{\'a}r, R.~Girshick, K.~He, B.~Hariharan, and S.~Belongie,
  ``Feature pyramid networks for object detection,'' in \emph{Proc. IEEE Conf.
  Comput. Vis. Pattern Recognit. (CVPR)}, 2017, pp. 2117--2125.

\bibitem{hwang2015kaist}
S.~Hwang, J.~Park, N.~Kim, Y.~Choi, and I.~S. Kweon, ``Multispectral pedestrian
  detection: Benchmark dataset and baseline,'' in \emph{Proc. IEEE Conf.
  Comput. Vis. Pattern Recognit. (CVPR)}, 2015, pp. 1037--1045.

\bibitem{liu2016halfway}
J.~Liu, S.~Zhang, S.~Wang, and D.~N. Metaxas, ``Multispectral deep neural
  networks for pedestrian detection,'' in \emph{Proc. Brit. Mach. Vis. Conf.
  (BMVC)}, 2016, pp. 73.1--73.13.

\bibitem{konig2017fusionrpn}
D.~K{\"o}nig, M.~Adam, C.~Jarvers, G.~Layher, H.~Neumann, and M.~Teutsch,
  ``Fully convolutional region proposal networks for multispectral person
  detection,'' in \emph{Proc. IEEE Conf. Comput. Vis. Pattern Recognit.
  Workshops (CVPRW)}, 2017, pp. 49--56.

\bibitem{li2019iafrcnn}
C.~Li, D.~Song, R.~Tong, and M.~Tang, ``Illumination-aware faster {R-CNN} for
  robust multispectral pedestrian detection,'' \emph{Pattern Recognit.},
  vol.~85, pp. 161--171, 2019.

\bibitem{guan2019iatdnn}
D.~Guan, Y.~Cao, J.~Yang, Y.~Cao, and M.~Y. Yang, ``Fusion of multispectral
  data through illumination-aware deep neural networks for pedestrian
  detection,'' \emph{Information Fusion}, vol.~50, pp. 148--157, 2019.

\bibitem{zhang2019cian}
L.~Zhang \emph{et~al.}, ``Cross-modality interactive attention network for
  multispectral pedestrian detection,'' \emph{Information Fusion}, vol.~50, pp.
  20--29, 2019.

\bibitem{zhang2021gaff}
H.~Zhang, E.~Fromont, S.~Lef{\`e}vre, and B.~Avignon, ``Guided attentive
  feature fusion for multispectral pedestrian detection,'' in \emph{Proc.
  IEEE/CVF Winter Conf. Appl. Comput. Vis. (WACV)}, 2021, pp. 72--80.

\bibitem{shen2024icafusion}
J.~Shen, Y.~Chen, Y.~Liu, X.~Zuo, H.~Fan, and W.~Yang, ``{ICAFusion}: Iterative
  cross-attention guided feature fusion for multispectral object detection,''
  \emph{Pattern Recognit.}, vol. 145, p. 109913, 2024.

\bibitem{xing2024msdetr}
Y.~Xing \emph{et~al.}, ``{MS-DETR}: Multispectral pedestrian detection
  transformer with loosely coupled fusion and modality-balanced optimization,''
  \emph{IEEE Trans. Intell. Transp. Syst.}, vol.~25, no.~12, pp.
  20\,628--20\,642, 2024.

\bibitem{guo2024damsdet}
J.~Guo, C.~Gao, F.~Liu, D.~Meng, and X.~Gao, ``{DAMSDet}: Dynamic adaptive
  multispectral detection transformer with competitive query selection and
  adaptive feature fusion,'' in \emph{Proc. Eur. Conf. Comput. Vis. (ECCV)},
  ser. Lecture Notes in Computer Science, vol. 15085, 2024, pp. 464--481.

\bibitem{li2018msds}
C.~Li, D.~Song, R.~Tong, and M.~Tang, ``Multispectral pedestrian detection via
  simultaneous detection and segmentation,'' in \emph{Proc. Brit. Mach. Vis.
  Conf. (BMVC)}, 2018, paper 225, 12 pages.

\bibitem{zhang2025tfdet}
X.~Zhang \emph{et~al.}, ``{TFDet}: Target-aware fusion for {RGB-T} pedestrian
  detection,'' \emph{IEEE Trans. Neural Netw. Learn. Syst.}, vol.~36, no.~7,
  pp. 13\,276--13\,290, 2025.

\bibitem{kim2021mlpd}
J.~Kim, H.~Kim, T.~Kim, N.~Kim, and Y.~Choi, ``{MLPD}: Multi-label pedestrian
  detector in multispectral domain,'' \emph{IEEE Robot. Autom. Lett.}, vol.~6,
  no.~4, pp. 7846--7853, 2021.

\bibitem{liu2022crossmodal}
T.~Liu, K.-M. Lam, R.~Zhao, and G.~Qiu, ``Deep cross-modal representation
  learning and distillation for illumination-invariant pedestrian detection,''
  \emph{IEEE Trans. Circuits Syst. Video Technol.}, vol.~32, no.~1, pp.
  315--329, 2022.

\bibitem{zhang2019arcnn}
L.~Zhang, X.~Zhu, X.~Chen, X.~Yang, Z.~Lei, and Z.~Liu, ``Weakly aligned
  cross-modal learning for multispectral pedestrian detection,'' in \emph{Proc.
  IEEE/CVF Int. Conf. Comput. Vis. (ICCV)}, 2019, pp. 5127--5137.

\bibitem{fu2024cfdetr}
H.~Fu, J.~Yuan, G.~Zhong, X.~He, J.~Lin, and Z.~Li, ``{CF-Deformable DETR}: An
  end-to-end alignment-free model for weakly aligned visible-infrared object
  detection,'' in \emph{Proc. Int. Joint Conf. Artif. Intell. (IJCAI)}, 2024,
  pp. 758--766.

\bibitem{zhou2020mbnet}
K.~Zhou, L.~Chen, and X.~Cao, ``Improving multispectral pedestrian detection by
  addressing modality imbalance problems,'' in \emph{Proc. Eur. Conf. Comput.
  Vis. (ECCV)}, ser. Lecture Notes in Computer Science, vol. 12363, 2020, pp.
  787--803.

\bibitem{kim2022uncertainty}
J.~U. Kim, S.~Park, and Y.~M. Ro, ``Uncertainty-guided cross-modal learning for
  robust multispectral pedestrian detection,'' \emph{IEEE Trans. Circuits Syst.
  Video Technol.}, vol.~32, no.~3, pp. 1510--1523, 2022.

\bibitem{zhang2024mmpedestron}
Y.~Zhang, W.~Zeng, S.~Jin, C.~Qian, P.~Luo, and W.~Liu, ``When pedestrian
  detection meets multi-modal learning: Generalist model and benchmark
  dataset,'' in \emph{Proc. Eur. Conf. Comput. Vis. (ECCV)}, ser. Lecture Notes
  in Computer Science, vol. 15106, 2024, pp. 430--448.

\bibitem{krotosky2007multimodal}
S.~J. Krotosky and M.~M. Trivedi, ``On color-, infrared-, and multimodal-stereo
  approaches to pedestrian detection,'' \emph{IEEE Trans. Intell. Transp.
  Syst.}, vol.~8, no.~4, pp. 619--629, 2007.

\bibitem{gonzalez2016cvc14}
A.~Gonz{\'a}lez \emph{et~al.}, ``Pedestrian detection at day/night time with
  visible and {FIR} cameras: A comparison,'' \emph{Sensors}, vol.~16, no.~6, p.
  820, 2016.

\bibitem{jirjees2026ltvyolo}
A.~Jirjees, R.~Myers, M.~H. Ikram, and M.~H. Zaki, ``{LTV-YOLO}: A lightweight
  thermal object detector for young pedestrians in adverse conditions,''
  \emph{arXiv:2601.11662}, 2026.

\bibitem{wan2025yolov11rgbt}
D.~Wan \emph{et~al.}, ``{YOLOv11-RGBT}: Towards a comprehensive single-stage
  multispectral object detection framework,'' \emph{arXiv:2506.14696}, 2025.

\bibitem{dai2021tirnet}
X.~Dai, X.~Yuan, and X.~Wei, ``{TIRNet}: Object detection in thermal infrared
  images for autonomous driving,'' \emph{Applied Intelligence}, vol.~51, no.~3,
  pp. 1244--1261, 2021.

\bibitem{munir2022underexposure}
F.~Munir, S.~Azam, M.~A. Rafique, A.~M. Sheri, M.~Jeon, and W.~Pedrycz,
  ``Exploring thermal images for object detection in underexposure regions for
  autonomous driving,'' \emph{Applied Soft Computing}, vol. 121, p. 108793,
  2022.

\bibitem{kim2021cuedrecall}
J.~U. Kim, S.~Park, and Y.~M. Ro, ``Robust small-scale pedestrian detection
  with cued recall via memory learning,'' in \emph{Proc. IEEE/CVF Int. Conf.
  Comput. Vis. (ICCV)}, 2021, pp. 3050--3059.

\bibitem{herrmann2018cnn}
C.~Herrmann, M.~Ruf, and J.~Beyerer, ``{CNN}-based thermal infrared person
  detection by domain adaptation,'' in \emph{Proc. SPIE Autonomous Systems:
  Sensors, Vehicles, Security, and the Internet of Everything}, vol. 10643,
  2018, p. 1064308.

\bibitem{kieu2019privacy}
M.~Kieu, A.~D. Bagdanov, M.~Bertini, and A.~{Del Bimbo}, ``Domain adaptation
  for privacy-preserving pedestrian detection in thermal imagery,'' in
  \emph{Proc. Int. Conf. Image Anal. Process. (ICIAP)}, ser. Lecture Notes in
  Computer Science, vol. 11752, 2019, pp. 203--213.

\bibitem{kieu2021layerwise}
M.~Kieu, A.~D. Bagdanov, and M.~Bertini, ``Bottom-up and layerwise domain
  adaptation for pedestrian detection in thermal images,'' \emph{ACM Trans.
  Multimedia Comput. Commun. Appl.}, vol.~17, no.~1, pp. 1--19, 2021, art. no.
  32.

\bibitem{guo2019domainadaptive}
T.~Guo, C.~P. Huynh, and M.~Solh, ``Domain-adaptive pedestrian detection in
  thermal images,'' in \emph{Proc. IEEE Int. Conf. Image Process. (ICIP)},
  2019, pp. 1660--1664.

\bibitem{vs2022metauda}
V.~VS, D.~Poster, S.~You, S.~Hu, and V.~M. Patel, ``{Meta-UDA}: Unsupervised
  domain adaptive thermal object detection using meta-learning,'' in
  \emph{Proc. IEEE/CVF Winter Conf. Appl. Comput. Vis. (WACV)}, 2022, pp.
  1412--1421.

\bibitem{munir2021sstn}
F.~Munir, S.~Azam, and M.~Jeon, ``{SSTN}: Self-supervised domain adaptation
  thermal object detection for autonomous driving,'' in \emph{Proc. IEEE/RSJ
  Int. Conf. Intell. Robots Syst. (IROS)}, 2021, pp. 206--213.

\bibitem{contrastkd2025}
S.~Kim and J.~An, ``Contrast-guided cross-modal distillation for thermal object
  detection,'' \emph{arXiv:2511.01435}, 2025.

\bibitem{ranasinghe2026thermaldet}
Y.~Ranasinghe, E.~Schenck, F.~Yellin, S.~Hu, C.~Funk, and V.~M. Patel,
  ``{Thermal-Det}: Language-guided cross-modal distillation for open-vocabulary
  thermal object detection,'' in \emph{Proc. IEEE/CVF Conf. Comput. Vis.
  Pattern Recognit. (CVPR)}, 2026, pp. 34\,628--34\,637.

\bibitem{xie2024hallucination}
Q.~Xie, T.-Y. Cheng, Z.~Dai, V.~Tran, N.~Trigoni, and A.~Markham,
  ``Illumination-aware hallucination-based domain adaptation for thermal
  pedestrian detection,'' \emph{IEEE Trans. Intell. Transp. Syst.}, vol.~25,
  no.~1, pp. 315--326, 2024.

\bibitem{li2025pseudovisible}
T.~Li \emph{et~al.}, ``Pseudo visible feature fine-grained fusion for thermal
  object detection,'' in \emph{Proc. IEEE/CVF Conf. Comput. Vis. Pattern
  Recognit. (CVPR)}, 2025, pp. 6710--6719.

\bibitem{li2024ida}
S.~Li, M.~Ye, L.~Ji, S.~Tang, Y.~Gan, and X.~Zhu, ``Illumination
  distribution-aware thermal pedestrian detection,'' \emph{IEEE Trans. Intell.
  Transp. Syst.}, vol.~25, no.~11, pp. 18\,688--18\,700, 2024.

\bibitem{hu2023dpmn}
Y.~Hu, N.~Zhang, and L.~Weng, ``Retrieve the visible feature to improve thermal
  pedestrian detection using discrepancy preserving memory network,'' in
  \emph{Proc. IEEE Int. Conf. Image Process. (ICIP)}, 2023, pp. 1125--1129.

\bibitem{park2022associating}
S.~Park, D.~H. Choi, J.~U. Kim, and Y.~M. Ro, ``Robust thermal infrared
  pedestrian detection by associating visible pedestrian knowledge,'' in
  \emph{Proc. IEEE Int. Conf. Acoust., Speech Signal Process. (ICASSP)}, 2022,
  pp. 4468--4472.

\bibitem{shi2020infodrop}
B.~Shi, D.~Zhang, Q.~Dai, Z.~Zhu, Y.~Mu, and J.~Wang, ``Informative dropout for
  robust representation learning: A shape-bias perspective,'' in \emph{Proc.
  Int. Conf. Mach. Learn. (ICML)}, ser. Proceedings of Machine Learning
  Research, vol. 119, 2020, pp. 8828--8839.

\bibitem{pham2020variance}
H.~V. Pham \emph{et~al.}, ``Problems and opportunities in training deep
  learning software systems: An analysis of variance,'' in \emph{Proc. IEEE/ACM
  Int. Conf. Autom. Softw. Eng. (ASE)}, 2020, pp. 771--783.

\bibitem{bolya2020tide}
D.~Bolya, S.~Foley, J.~Hays, and J.~Hoffman, ``{TIDE}: A general toolbox for
  identifying object detection errors,'' in \emph{Proc. Eur. Conf. Comput. Vis.
  (ECCV)}, ser. Lecture Notes in Computer Science, vol. 12348, 2020, pp.
  558--573.

\bibitem{dollar2012pedestrian}
P.~Doll{\'a}r, C.~Wojek, B.~Schiele, and P.~Perona, ``Pedestrian detection: An
  evaluation of the state of the art,'' \emph{IEEE Trans. Pattern Anal. Mach.
  Intell.}, vol.~34, no.~4, pp. 743--761, 2012.

\bibitem{zhang2016howfar}
S.~Zhang, R.~Benenson, M.~Omran, J.~Hosang, and B.~Schiele, ``How far are we
  from solving pedestrian detection?'' in \emph{Proc. IEEE Conf. Comput. Vis.
  Pattern Recognit. (CVPR)}, 2016, pp. 1259--1267.

\bibitem{medeiros2026wiseod}
H.~R. Medeiros, A.~Belal, M.~Aminbeidokhti, E.~Granger, and M.~Pedersoli,
  ``{WiSE-OD}: Benchmarking robustness in infrared object detection,'' in
  \emph{Proc. IEEE/CVF Winter Conf. Appl. Comput. Vis. (WACV)}, 2026, pp.
  4912--4921.

\bibitem{olmeda2012contrast}
D.~Olmeda, A.~de~la Escalera, and J.~M. Armingol, ``Contrast invariant features
  for human detection in far infrared images,'' in \emph{Proc. IEEE Intell.
  Veh. Symp. (IV)}, 2012, pp. 117--122.

\bibitem{flir}
{Teledyne FLIR}, ``{FLIR} thermal dataset for algorithm training ({ADAS}
  v1.3),'' \url{https://oem.flir.com/solutions/automotive/adas-dataset-form/},
  2019, thermal ADAS dataset v1.3; accessed 2026-10-24.

\bibitem{xu2019scut}
Z.~Xu, J.~Zhuang, Q.~Liu, J.~Zhou, and S.~Peng, ``Benchmarking a large-scale
  {FIR} dataset for on-road pedestrian detection,'' \emph{Infrared Physics \&
  Technology}, vol.~96, pp. 199--208, 2019.

\bibitem{jia2021llvip}
X.~Jia, C.~Zhu, M.~Li, W.~Tang, and W.~Zhou, ``{LLVIP}: A visible-infrared
  paired dataset for low-light vision,'' in \emph{Proc. IEEE/CVF Int. Conf.
  Comput. Vis. Workshops (ICCVW)}, 2021, pp. 3496--3504.

\bibitem{zhang2021vfnet}
H.~Zhang, Y.~Wang, F.~Dayoub, and N.~S{\"u}nderhauf, ``{VarifocalNet}: An
  {IoU}-aware dense object detector,'' in \emph{Proc. IEEE/CVF Conf. Comput.
  Vis. Pattern Recognit. (CVPR)}, 2021, pp. 8514--8523.

\bibitem{chen2019mmdetection}
K.~Chen \emph{et~al.}, ``{MMDetection}: Open {MMLab} detection toolbox and
  benchmark,'' \emph{arXiv:1906.07155}, 2019.

\bibitem{ren2015faster}
S.~Ren, K.~He, R.~Girshick, and J.~Sun, ``Faster {R-CNN}: Towards real-time
  object detection with region proposal networks,'' in \emph{Proc. Adv. Neural
  Inf. Process. Syst. (NeurIPS)}, vol.~28, 2015, pp. 91--99.

\bibitem{zhang2023dino}
H.~Zhang \emph{et~al.}, ``{DINO}: {DETR} with improved denoising anchor boxes
  for end-to-end object detection,'' in \emph{Proc. Int. Conf. Learn.
  Represent. (ICLR)}, 2023, pp. 8587--8605.

\bibitem{lyu2022rtmdet}
C.~Lyu \emph{et~al.}, ``{RTMDet}: An empirical study of designing real-time
  object detectors,'' \emph{arXiv:2212.07784}, 2022.

\bibitem{liu2021swin}
Z.~Liu \emph{et~al.}, ``Swin transformer: Hierarchical vision transformer using
  shifted windows,'' in \emph{Proc. IEEE/CVF Int. Conf. Comput. Vis. (ICCV)},
  2021, pp. 10\,012--10\,022.

\bibitem{zhao2022irst}
M.~Zhao, W.~Li, L.~Li, J.~Hu, P.~Ma, and R.~Tao, ``Single-frame infrared
  small-target detection: A survey,'' \emph{IEEE Geosci. Remote Sens. Mag.},
  vol.~10, no.~2, pp. 87--119, 2022.

\bibitem{zoph2020augment}
B.~Zoph, E.~D. Cubuk, G.~Ghiasi, T.-Y. Lin, J.~Shlens, and Q.~V. Le, ``Learning
  data augmentation strategies for object detection,'' in \emph{Proc. Eur.
  Conf. Comput. Vis. (ECCV)}, ser. Lecture Notes in Computer Science, vol.
  12372, 2020, pp. 566--583.

\bibitem{yao2022wavevit}
T.~Yao, Y.~Pan, Y.~Li, C.-W. Ngo, and T.~Mei, ``{Wave-ViT}: Unifying wavelet
  and transformers for visual representation learning,'' in \emph{Proc. Eur.
  Conf. Comput. Vis. (ECCV)}, ser. Lecture Notes in Computer Science, vol.
  13685, 2022, pp. 328--345.

\bibitem{efron1993bootstrap}
B.~Efron and R.~J. Tibshirani, \emph{An Introduction to the Bootstrap}, ser.
  Monographs on Statistics and Applied Probability.\hskip 1em plus 0.5em minus
  0.4em\relax New York, NY, USA: Chapman \& Hall, 1993, no.~57.

\bibitem{field2007clustered}
C.~A. Field and A.~H. Welsh, ``Bootstrapping clustered data,'' \emph{J. Roy.
  Statist. Soc. B}, vol.~69, no.~3, pp. 369--390, 2007.

\bibitem{kunsch1989jackknife}
H.~R. K{\"u}nsch, ``The jackknife and the bootstrap for general stationary
  observations,'' \emph{Ann. Statist.}, vol.~17, no.~3, pp. 1217--1241, 1989.

\bibitem{zhuang2022randomness}
D.~Zhuang, X.~Zhang, S.~L. Song, and S.~Hooker, ``Randomness in neural network
  training: Characterizing the impact of tooling,'' in \emph{Proc. Mach. Learn.
  Syst. (MLSys)}, vol.~4, 2022, pp. 316--336.

\bibitem{summers2021nondeterminism}
C.~Summers and M.~J. Dinneen, ``Nondeterminism and instability in neural
  network optimization,'' in \emph{Proc. Int. Conf. Mach. Learn. (ICML)}, ser.
  Proceedings of Machine Learning Research, vol. 139, 2021, pp. 9913--9922.

\bibitem{chen2022proben}
Y.-T. Chen, J.~Shi, Z.~Ye, C.~Mertz, D.~Ramanan, and S.~Kong, ``Multimodal
  object detection via probabilistic ensembling,'' in \emph{Proc. Eur. Conf.
  Comput. Vis. (ECCV)}, ser. Lecture Notes in Computer Science, vol. 13669,
  2022, pp. 139--158.

\bibitem{maheshwari2026anythermal}
P.~Maheshwari \emph{et~al.}, ``{AnyThermal}: Towards learning universal
  representations for thermal perception,'' in \emph{Proc. IEEE Int. Conf.
  Robot. Autom. (ICRA)}, 2026, pp. 5038--5045.

\bibitem{mao2025univ}
F.~Mao, S.~Wang, J.~Mei \emph{et~al.}, ``{UNIV}: Unified foundation model for
  infrared and visible modalities,'' \emph{arXiv:2509.15642}, 2025.

\bibitem{shrivastava2026thermeval}
A.~Shrivastava, K.~Gangani, L.~Jain, M.~Goel, and N.~Batra, ``{ThermEval}: A
  structured benchmark for evaluation of vision-language models on thermal
  imagery,'' in \emph{Proc. 32nd ACM SIGKDD Conf. Knowl. Discovery Data Mining
  (KDD)}, vol.~2, 2026, pp. 9789--9800.

\end{thebibliography}



\section*{Supplementary material}

# Supplementary Material for “What Limits Thermal Infrared Object Detection? A Controlled Study across Five Benchmarks”

## S1. Evaluation and training details

Every configuration of Sections III-B and III-D of the main text was trained with three seeds. Training images without an annotated box were excluded, which leaves 12024 of the 12025 training images on LLVIP [S1], 7571 of 7601 on KAIST [S2], 7859 of 8862 on FLIR [S3], 1561 of 3618 on CVC-14 [S4] and 7508 of 10796 on SCUT-FIR [S5]. The SCUT-FIR training split is every fifth image of the provider’s single-class training list. The test sets contain 3463 images on LLVIP, 2252 on KAIST, 1366 on FLIR and 1434 on CVC-14. For SCUT-FIR, Xu et al. [S5] describe test frames at an interval of 25 frames, which yields our 4104-image test set, while the released code samples every 20th frame. That frame list is not available as images, so we use the 25-frame interval of the paper. The test boxes in Table I of the main text are the evaluated ones, which exclude 864 boxes marked as ignore on KAIST and 2434 boxes marked as crowd or ignore on SCUT-FIR. All models were trained from ImageNet-pretrained backbones on four RTX 2080 Ti GPUs, with two images per GPU and gradient accumulation over two iterations. In the shared training pipeline, images are flipped horizontally with probability 0.5 and are then processed by one of two branches. The first branch resizes the image to a random shorter side between 480 and 800 px. The second branch resizes it to a shorter side of 400, 500 or 600 px, crops a random region of 512–640 px per side and then applies the resizing of the first branch. RTMDet-s [S6] is thus trained without its original mosaic augmentation and long schedule, and no recipe was tuned for an individual detector. Table S1 lists the optimizer, schedule and test settings of each detector family, taken from the configuration files that each training run saved.

On LLVIP, the re-evaluated TIR models are the YOLOv5l baseline of the benchmark, 18 YOLO checkpoints released with YOLOv11-RGBT [S7], PFGF [S8] and HalluciDet [S9]. On KAIST, the re-evaluated TIR models are TC Det [S10], IDA [S11], FreqKD [S12] and the thermal model of ProbEn [S13], and the re-evaluated multispectral models are the ensemble of ProbEn, 13 deep fusion methods [S14]–[S26] and the aggregate channel features (ACF) baseline of KAIST. Table IV of the main text names all KAIST models. Table S2 lists the released KAIST models whose re-evaluated Reasonable MR differs from the published one or that were selected with test images. The ProbEn ensemble combines the RGB and thermal detectors of ProbEn with the released detections of GAFF. Except for ICAFusion and TFDet, the released result files of the multispectral models reproduce the reported Reasonable MR exactly, for example 7.58 for MLPD and 8.13 for MBNet. On LLVIP, PFGF was scored from its released result file. The YOLOv11-RGBT checkpoints were selected on the test set, the LLVIP baseline and the released PFGF configurations validate only on the test set, and HalluciDet was selected on part of its training split.

The evaluator of the TC Det authors follows the Caltech protocol [S27] with pedestrians at least 50 px tall and a fixed box aspect ratio. It gives 27.10 for the TC Det result file and 18.92 for the IDA result file, whose authors use the same evaluator, so both differences arise from the evaluation protocol. For FreqKD, both values refer to the 967 test images of its validation split, and its MR on all 2252 test images is 33.97. We reconstructed this split from the original KAIST test annotations, and on it our inference reproduces the COCO mAP recorded in the released checkpoint to within 0.1 points. The paper does not name the test annotations behind the value of 11.9, so the difference could not be traced. The repository of ICAFusion states that the released files come from a later version of the code with the same fusion module. The released TFDet file, which gives 4.46, was computed on test images in which its authors had filled the boxes of the non-person test annotations with the mean pixel value of the dataset, so we ran its checkpoint on the original test images. On the filled test images, the same pipeline reproduces the released detections exactly.

All reported values are FP32 evaluations of the final-epoch models unless they are marked as logged. Over the 33 runs of RTMDet-s, of VFNet-Swin-T and of VFNet-R50 on CVC-14 and SCUT-FIR, the FP32 mAP differs by at most 0.07 points from the mAP logged at the final epoch. For CVC-14 and SCUT-FIR, the provided annotations were converted to COCO format for mAP. All mAP, MR and recall values are given in percent and their differences in percentage points. The bootstrap clusters are the 16 test sequences on KAIST, 50 sequence groups derived from file names on SCUT-FIR and the seven file-name prefixes on LLVIP. FLIR and CVC-14 lack sequence identifiers, so their clusters are blocks of 20 consecutive images.

## S2. Training variance

Table S3 gives the scores of the individual seeds of the four detectors of Table II of the main text.

Table S4 lists the runs of VFNet-R50 with identical configuration and seed that underlie Table III of the main text. The saved configurations of these runs differ only in the output folder, so their differences arise from nondeterministic operations in GPU training. All models were trained without the deterministic modes of MMEngine and PyTorch. In MMCV, the backward

TABLE S1
Optimizer, schedule and test settings per detector family. Learning-rate steps divide the rate by 10 after the given epochs. Precision refers to training, and AMP is automatic mixed precision with dynamic loss scaling. The test settings are the standard MMDetection [S28] settings of each family.

| Detector | Optimizer | Warm-up | Steps | Precision | Test post-processing |
|---|---|---|---|---|---|
| VFNet-R50 [S29] (all variants) | SGD, lr 0.002, momentum 0.9, wd $10^{-4}$ | 1000 it. | 16, 22, 34 | AMP | NMS IoU 0.6, score ≥0.05, ≤100 detections |
| VFNet-Swin-T [S30] | AdamW, lr $10^{-4}$, wd 0.05 | 1000 it. | 16, 22, 34 | AMP | as VFNet-R50 |
| Faster R-CNN [S31], with and without P2 | SGD, lr 0.02, momentum 0.9, wd $10^{-4}$ | 500 it. | 27, 33 | AMP | 1000 proposals, NMS IoU 0.5, score ≥0.05, ≤100 detections |
| DINO [S32] | AdamW, lr $10^{-4}$, backbone lr ×0.1, wd $10^{-4}$, gradient clip 0.1 | none | 30 | FP32 | 900 queries, top 300 detections, no NMS |
| RTMDet-s | AdamW, lr $2.5 \times 10^{-4}$, wd 0.05 | 1000 it. | 27, 33 | AMP | NMS IoU 0.65, score ≥0.001, ≤300 detections |

TABLE S2
Released KAIST models whose re-evaluated Reasonable MR differs from the published one or that were selected with test images. The detections come from the released result file or from our inference with the released checkpoint. †On the 967 test images of its validation split.

| Method | Input | Detections | MR, ours↓ | MR, paper↓ | Selected on |
|---|---|---|---|---|---|
| TFDet | RGB+TIR | checkpoint | 4.75 | 4.47 | test set, after every epoch of a fine-tuning run |
| ProbEn | RGB+TIR | result file | 5.14 | 5.14 | test set |
| ICAFusion | RGB+TIR | result file | 7.34 | 7.17 | test set, used as validation set |
| IDA | TIR | result file | 16.76 | 18.93 | none, fixed number of epochs |
| ProbEn (thermal) | TIR | checkpoint | 19.39 | 18.99 | test set |
| TC Det | TIR | result file | 21.50 | 27.11 | part of the training split |
| FreqKD | TIR | checkpoint | 28.51† | 11.9† | 967 of the 2252 test images |

passes of the deformable convolution in the VFNet head, of RoIAlign in Faster R-CNN and of the multi-scale deformable attention in DINO accumulate gradients with atomic additions, whose order varies between runs, and the deterministic mode of PyTorch does not apply to these operations.

TABLE S3
Scores of the individual seeds of the four detectors of Table II of the main text, evaluated in FP32. The MR columns give the Reasonable MR overall, by day and at night. The means and ranges of Table II are computed from these scores before rounding.

| | | mAP | | | KAIST MR↓ | | |
|---|---|---|---|---|---|---|---|
| Detector | Seed | LLVIP | KAIST | FLIR | Overall | Day | Night |
| VFNet-R50 | 0 | 61.39 | 30.07 | 37.75 | 25.93 | 33.37 | 12.12 |
| | 1 | 61.23 | 30.73 | 37.52 | 21.99 | 26.68 | 12.64 |
| | 2 | 62.60 | 29.84 | 37.59 | 23.89 | 29.85 | 11.83 |
| Faster R-CNN | 0 | 57.73 | 28.80 | 38.14 | 23.04 | 30.11 | 9.91 |
| | 1 | 58.70 | 28.51 | 38.68 | 23.36 | 29.38 | 11.86 |
| | 2 | 59.07 | 28.97 | 38.68 | 21.70 | 27.39 | 11.34 |
| DINO | 0 | 59.91 | 29.91 | 37.53 | 25.13 | 32.56 | 11.89 |
| | 1 | 59.19 | 30.02 | 37.97 | 23.75 | 30.09 | 12.49 |
| | 2 | 58.90 | 29.33 | 37.39 | 26.58 | 34.84 | 10.94 |
| RTMDet-s | 0 | 63.30 | 30.10 | 38.50 | 24.55 | 31.42 | 11.36 |
| | 1 | 61.70 | 30.32 | 38.44 | 24.51 | 31.51 | 11.37 |
| | 2 | 64.46 | 30.28 | 38.13 | 25.34 | 32.16 | 12.12 |

## S3. Recall by object size and local contrast

Table S5 gives the mAP of every detector without and with P2 and the change of each seed pair. With VFNet, P2 raises mAP on FLIR, CVC-14 and SCUT-FIR by 1.90 to 3.41 points in the twelve seed pairs. On LLVIP, where fewer than 0.1% of the test boxes are smaller than 32 px, P2 changes the mAP of VFNet-R50 by +0.37, +2.67 and −0.62 points in the three seed pairs and by +0.80 points on average, with a 95% CI of $[-0.05, 1.52]$ from resampling the seven file-name prefixes.

The 60 KAIST test boxes of the visibility audit were fixed with sampling seed 0 before labeling. They comprise 30 boxes from the low-z quartile missed by baseline seeds 0 and 1, 15 boxes from the same quartile detected by both, and 15 boxes

TABLE S4
RUNS OF VFNET-R50 ON KAIST WITH IDENTICAL CONFIGURATION AND SEED, EVALUATED IN FP32. THE MR COLUMNS GIVE THE REASONABLE MR OVERALL, BY DAY AND AT NIGHT.

| Input and run | mAP | MR↓ | Day MR↓ | Night MR↓ |
|---|---|---|---|---|
| TIR, seed 0, original run | 30.07 | 25.93 | 33.37 | 12.12 |
| TIR, seed 0, rerun 1 | 30.59 | 23.39 | 29.30 | 11.76 |
| TIR, seed 0, rerun 2 | 30.29 | 23.45 | 29.10 | 12.73 |
| RGB+TIR, seed 0, run 1 | 35.30 | 13.97 | 16.98 | 8.59 |
| RGB+TIR, seed 0, run 2 | 35.47 | 14.86 | 17.03 | 11.51 |
| RGB+TIR, seed 0, run 3 | 35.72 | 13.33 | 15.22 | 10.26 |

from the highest quartile detected by both, using the fixed audit quartile cutoffs 0.323 and 0.942. The interface showed a close crop and a wider context of each box in shuffled order, with the contrast, split and detection status hidden. Labels were clear (immediately recognizable), faint (recognizable with careful inspection), invisible (no recognizable person), offset (visible person with a misaligned box), not-person and unsure. Table S6 reports the annotator's labels. The main text counts clear, faint and offset boxes as recognizable, invisible boxes as not recognizable and unsure boxes as not judged. The labels were assigned by a single annotator. The same session covered 200 training boxes, whose labels are part of the released label file.

TABLE S5
EFFECT OF P2. ΔMR IS THE CHANGE OF THE REASONABLE MR ON KAIST. †FASTER R-CNN USES P2 BY DEFAULT.

| Benchmark | Detector | mAP w/o P2 | mAP with P2 | ΔmAP per seed | mean ΔmAP | $\Delta\mathrm{mAP}_S$ | ΔMR↓ |
|---|---|---|---|---|---|---|---|
| FLIR | VFNet-R50 | 37.62 | 39.89 | +2.10 / +2.35 / +2.38 | +2.28 | +3.22 | – |
| FLIR | VFNet-Swin-T | 40.73 | 42.73 | +1.91 / +1.91 / +2.18 | +2.00 | +2.89 | – |
| FLIR | Faster R-CNN† | 32.98 | 38.50 | +5.25 / +5.87 / +5.44 | +5.52 | +12.72 | – |
| CVC-14 | VFNet-R50 | 50.52 | 53.26 | +2.28 / +3.41 / +2.50 | +2.73 | +4.04 | – |
| SCUT-FIR | VFNet-R50 | 49.01 | 50.98 | +2.00 / +1.90 / +2.04 | +1.98 | +3.29 | – |
| KAIST | VFNet-R50 | 30.21 | 30.67 | +0.63 / −0.25 / +1.00 | +0.46 | +1.23 | +0.12 |
| KAIST | VFNet-Swin-T | 31.83 | 31.85 | +0.14 / −0.48 / +0.41 | +0.02 | +0.32 | +0.57 |
| KAIST | Faster R-CNN† | 29.17 | 28.76 | −0.44 / −0.78 / −0.02 | −0.41 | +0.24 | +1.25 |

TABLE S6
VISIBILITY AUDIT LABELS OF ONE ANNOTATOR FOR KAIST TEST PEDESTRIANS. THE COLUMNS ARE THE SAMPLING STRATA, NAMELY PEDESTRIANS OF THE LOW-Z QUARTILE MISSED OR DETECTED BY BOTH BASELINE SEEDS 0 AND 1 AND PEDESTRIANS OF THE HIGHEST QUARTILE DETECTED BY BOTH.

| Label | Low $z$, missed ($n = 30$) | Low $z$, detected ($n = 15$) | High $z$, detected ($n = 15$) |
|---|---|---|---|
| clear | 1 | 11 | 11 |
| faint | 9 | 4 | 3 |
| unsure | 15 | 0 | 1 |
| offset | 2 | 0 | 0 |
| invisible | 3 | 0 | 0 |
| not person | 0 | 0 | 0 |

## S4. COLD PEDESTRIANS

Table S7 counts the evaluated KAIST test pedestrians of each polarity bin, with their shares in daytime images and under occlusion and their distribution over the test sequences. Cold pedestrians are occluded more often than warm-high ones, so Table S8 gives the recall of the four polarity bins among unoccluded pedestrians for the 24 models of Table IV of the main text. Each subset has its own operating point.

Table S9 gives the paired differences between RTMDet-s, VFNet-Swin-T without and with P2 and VFNet-R50 in the recall of the four polarity bins and in the polarity gap, with paired sequence-bootstrap intervals. Table S10 gives the grid of nine polarity definitions and Table S11 gives six descriptive strata, both for the KAIST comparison of thermal and visible input to VFNet-R50 under one recipe. The intervals of these three tables use resampling seed 0. Draws lacking cold or warm-high positives are omitted from the intervals of the excess thermal gap, which leaves 496 of 500 draws for night and all 500 for the other strata. Table S12 gives the mAP, the MR and the cold and warm-high recall of VFNet-R50 with the three inputs.

## S5. CANDIDATE MODULES

Table S13 gives the insertion point and settings of each candidate module of Section III-D of the main text. Each module uses one setting on all benchmarks on which it was trained. The attention map of the thermal focus attention combines local

TABLE S7
The 3390 evaluated KAIST test pedestrians in 16 test sequences by polarity bin, for all heights and for pedestrians at least 32 px tall. Day: share in daytime images (%). Occluded: share with partial or heavy occlusion (%). Sequences: test sequences that contain the bin. Top two: pedestrians in its two largest sequences.

| Height | Bin | Pedestrians | Day | Occluded | Sequences | Top two |
|---|---|---|---|---|---|---|
| all | Cold | 189 | 92.6 | 45.0 | 14 | 86 |
| all | Zero | 225 | 89.8 | 32.0 | 15 | 87 |
| all | Warm-low | 896 | 79.4 | 24.0 | 16 | 315 |
| all | Warm-high | 2080 | 62.3 | 16.4 | 16 | 725 |
| ≥32 px | Cold | 184 | 93.5 | 46.2 | 14 | 86 |
| ≥32 px | Zero | 218 | 90.8 | 33.0 | 15 | 86 |
| ≥32 px | Warm-low | 872 | 80.2 | 24.4 | 16 | 314 |
| ≥32 px | Warm-high | 2020 | 63.5 | 16.7 | 16 | 722 |

TABLE S8
Recall at FPPI 0.1 of the four polarity bins among unoccluded KAIST pedestrians at least 32 px tall, mean over seeds for the models trained in this work. The bins contain 99 cold, 146 zero, 659 warm-low and 1682 warm-high pedestrians. $G$: polarity gap. *Trained in this work.

| Method | Input | Cold | Zero | Warm-low | Warm-high | $G$ |
|---|---|---|---|---|---|---|
| ICAFusion | RGB+TIR | 78.8 | 84.2 | 81.3 | 86.5 | 7.7 |
| MS-DETR | RGB+TIR | 76.8 | 82.9 | 81.9 | 86.4 | 9.7 |
| ProbEn | RGB+TIR | 70.7 | 79.5 | 80.0 | 84.9 | 14.2 |
| GAFF | RGB+TIR | 69.7 | 74.0 | 71.5 | 82.3 | 12.6 |
| MLPD | RGB+TIR | 65.7 | 71.9 | 71.3 | 80.5 | 14.8 |
| AR-CNN | RGB+TIR | 62.6 | 67.8 | 69.2 | 77.0 | 14.4 |
| MBNet | RGB+TIR | 62.6 | 68.5 | 64.9 | 76.6 | 14.0 |
| MSDS-RCNN | RGB+TIR | 61.6 | 70.5 | 70.9 | 77.4 | 15.8 |
| TFDet | RGB+TIR | 61.6 | 69.9 | 73.7 | 82.1 | 20.5 |
| CIAN | RGB+TIR | 58.6 | 70.5 | 66.3 | 75.6 | 17.0 |
| IDA | TIR | 53.5 | 61.0 | 65.1 | 75.3 | 21.7 |
| IAF R-CNN | RGB+TIR | 52.5 | 57.5 | 56.4 | 66.6 | 14.1 |
| VFNet-R50* | RGB+TIR | 52.2 | 62.3 | 64.0 | 73.6 | 21.4 |
| IATDNN+IAMSS | RGB+TIR | 50.5 | 56.2 | 53.1 | 59.9 | 9.4 |
| Halfway Fusion | RGB+TIR | 48.5 | 56.2 | 53.0 | 64.3 | 15.8 |
| VFNet-R50* | RGB | 45.8 | 47.9 | 50.8 | 54.6 | 8.8 |
| ProbEn (thermal) | TIR | 45.5 | 54.1 | 59.6 | 71.3 | 25.8 |
| FreqKD | TIR | 43.4 | 35.6 | 41.0 | 48.5 | 5.1 |
| Fusion RPN+BF | RGB+TIR | 42.4 | 45.9 | 49.0 | 59.5 | 17.1 |
| Faster R-CNN* | TIR | 42.1 | 51.4 | 55.3 | 68.4 | 26.3 |
| DINO* | TIR | 40.7 | 45.7 | 51.3 | 66.7 | 26.0 |
| TC Det | TIR | 36.4 | 48.6 | 54.3 | 63.4 | 27.0 |
| VFNet-R50* | TIR | 35.4 | 45.7 | 51.1 | 65.4 | 30.0 |
| ACF | RGB+TIR | 22.2 | 32.9 | 31.4 | 41.7 | 19.5 |

TABLE S9
Paired differences between detectors on KAIST in the recall at FPPI 0.1 of the four polarity bins and in the polarity gap $G$, for pedestrians at least 32 px tall and the mean over three seeds. Brackets give 95% CIs from 500 paired draws of the test sequences, with the three trained seeds of each model held fixed.

| Paired difference | ΔCold | ΔZero | ΔWarm-low | ΔWarm-high | $\Delta G$ |
|---|---|---|---|---|---|
| RTMDet-s minus VFNet-R50 | −0.5 [−4.6, 6.4] | 1.1 [−5.9, 6.4] | 1.1 [−0.6, 3.7] | −0.7 [−3.5, 2.3] | −0.2 [−4.9, 4.7] |
| VFNet-Swin-T minus VFNet-R50 | 2.4 [−0.2, 7.3] | 4.1 [−1.9, 7.1] | 4.1 [1.1, 8.5] | 2.2 [−0.2, 5.7] | −0.1 [−4.8, 3.5] |
| VFNet-Swin-T+P2 minus VFNet-Swin-T | 1.8 [−1.4, 7.7] | 0.5 [−3.0, 4.3] | −0.2 [−2.0, 1.2] | −0.1 [−1.9, 1.0] | −1.9 [−7.7, 1.3] |

feature statistics with an objectness map supervised by ground-truth boxes, similar to the segmentation supervision of MSDS-RCNN [S19]. On pairs of positives of the same object, the quality-ranking loss reinforces the IoU-aware classification targets of VFNet and GFL [S29], [S33], whereas ranking-based losses [S34] optimize the order of such pairs directly.

Table S14 gives the change of each of the three seed pairs in mAP and in the module-specific metric for the candidate modules of Table VII of the main text.

TABLE S10
Sensitivity of the KAIST polarity analysis to the ring expansion $r$ and the cold threshold $t$ for VFNet-R50 with thermal and with visible input, three seeds each. Pedestrians are at least 32 px tall, cold pedestrians have $z \leq -t$ and warm-high pedestrians $z > 0.5$. $n_{\mathrm{C}}$ and $n_{\mathrm{W}}$: numbers of cold and warm-high pedestrians. $G^{\mathrm{TIR}}$ and $G^{\mathrm{RGB}}$: polarity gaps with thermal and with visible input. $\Delta_{\mathrm{exc}} = G^{\mathrm{TIR}} - G^{\mathrm{RGB}}$: excess thermal gap. The paired CIs use 500 draws of the test sequences, with the trained seeds held fixed.

| Setting | $n_{\mathrm{C}}$ | $n_{\mathrm{W}}$ | $G^{\mathrm{TIR}}$ | $G^{\mathrm{RGB}}$ | $\Delta_{\mathrm{exc}}$ [95% CI] |
|---|---|---|---|---|---|
| $r = 0.25$, $t = 0.05$ | 240 | 1902 | 43.5 | 16.9 | +26.6 [+12.2, +46.5] |
| $r = 0.25$, $t = 0.1$ | 188 | 1902 | 44.6 | 16.9 | +27.7 [+13.8, +48.9] |
| $r = 0.25$, $t = 0.2$ | 109 | 1902 | 49.6 | 22.1 | +27.5 [+12.0, +52.3] |
| $r = 0.5$, $t = 0.05$ | 232 | 2020 | 34.8 | 19.4 | +15.3 [+5.0, +27.1] |
| $r = 0.5$, $t = 0.1$ | 184 | 2020 | 39.1 | 24.3 | +14.7 [+4.6, +27.7] |
| $r = 0.5$, $t = 0.2$ | 123 | 2020 | 39.6 | 26.2 | +13.4 [+2.7, +30.0] |
| $r = 1$, $t = 0.05$ | 231 | 2149 | 28.1 | 16.2 | +11.9 [+1.8, +26.3] |
| $r = 1$, $t = 0.1$ | 184 | 2149 | 30.5 | 17.5 | +13.1 [+3.5, +28.2] |
| $r = 1$, $t = 0.2$ | 118 | 2149 | 34.9 | 28.4 | +6.5 [−3.1, +21.7] |

TABLE S11
Descriptive strata of the KAIST polarity analysis at the reference definition with $r = 0.5$ and $t = 0.1$. The columns are those of Table S10. The night row restricts the evaluated images, and the other strata use all test images and ignore out-of-stratum ground truth. Each subset has its own operating point.

| Setting | $n_{\mathrm{C}}$ | $n_{\mathrm{W}}$ | $G^{\mathrm{TIR}}$ | $G^{\mathrm{RGB}}$ | $\Delta_{\mathrm{exc}}$ [95% CI] |
|---|---|---|---|---|---|
| height 32–64 px | 126 | 1219 | 29.9 | 14.4 | +15.5 [+3.5, +30.9] |
| height 64–128 px | 53 | 668 | 53.6 | 33.7 | +19.8 [+5.0, +44.2] |
| unoccluded | 99 | 1682 | 30.0 | 8.8 | +21.2 [+8.2, +34.1] |
| partial occlusion | 39 | 239 | 45.0 | 32.8 | +12.1 [−0.5, +32.9] |
| heavy occlusion | 46 | 99 | 34.5 | 27.7 | +6.8 [−3.3, +20.8] |
| night | 12 | 738 | 30.9 | 29.8 | +1.1 [−21.2, +47.2] |

TABLE S12
VFNet-R50 on KAIST with fused, visible and thermal input under one recipe. The mAP and MR cells give the seed mean and, in parentheses, the range over three seeds. $R_{\mathrm{C}}$ and $R_{\mathrm{W}}$: cold and warm-high recall (%) at FPPI 0.1 of pedestrians at least 32 px tall, mean over three seeds.

| | | MR↓ | | | | |
|---|---|---|---|---|---|---|
| Input | mAP | All | Day | Night | $R_{\mathrm{C}}$ | $R_{\mathrm{W}}$ |
| RGB+TIR | 35.12 (0.49) | 14.63 (1.02) | 17.19 (0.33) | 9.96 (2.07) | 34.8 | 70.5 |
| RGB | 23.82 (0.30) | 30.09 (0.20) | 24.46 (0.66) | 41.57 (1.18) | 26.3 | 50.6 |
| TIR | 30.21 (0.89) | 23.94 (3.93) | 29.97 (6.68) | 12.20 (0.81) | 23.0 | 62.1 |

TABLE S13
Insertion point and settings of the candidate modules on VFNet-R50.

| Module | Insertion point | Settings |
|---|---|---|
| InfoDrop [S35] | ResNet stem ($7 \times 7$ convolution and max pooling) | 9 sampled offsets within radius 3, bandwidth 1.0, temperature 0.5, drop rate 0.1, no InfoDrop in the residual stages |
| Thermal focus attention | backbone features C3–C5, before the FPN | 32 embedding channels, local-statistic radii 1, 3 and 5, attention from local information, box-supervised objectness and cross-level consistency, losses for objectness with weight 1.0, cross-level InfoNCE [S36] with weight 0.1 and sparsity with weight 0.01, zero-initialized fusion layer |
| Quality-ranking loss | VFNet head, ATSS [S37] positives, top 9 per level | pairs of positives of one object with IoU difference >0.1, each score pulled toward its IoU by a Bernoulli KL term, weight 0.05 |
| Local-contrast neck | after the FPN, each level P3–P7 | center-surround z-scores per channel with $3 \times 3$, $5 \times 5$ and $9 \times 9$ windows, 128 hidden channels, $\epsilon = 0.01$, clipped at $\pm 10$, residual with a per-channel scale, last $1 \times 1$ convolution zero-initialized |
| Polarity-inversion augmentation | training pipeline, after loading the boxes | applied to an image with probability 0.5 and to each person box with both sides ≥8 px with probability 0.5, background $B$ inpainted with the method of Telea [S38] from a ring of 0.5 box sizes per side, $I' = 2B - I$ inside the box with edges feathered over 0.15 of the shorter box side |
| Wavelet stem | ResNet stem max pooling | output = max pooling + $1 \times 1$ convolution of the Haar LH, HL and HH sub-bands, convolution zero-initialized |
| P2 (reference) | FPN | FPN from C2 with six levels P2–P7, head and ATSS strides extended to 4 |


\end{document}